\documentclass[letterpaper]{article} % DO NOT CHANGE THIS
\usepackage[preprint]{aaai2027}  % DO NOT CHANGE THIS
\usepackage[hyphens]{url}  % DO NOT CHANGE THIS
\usepackage{graphicx} % DO NOT CHANGE THIS
\usepackage{natbib}  % DO NOT CHANGE THIS AND DO NOT ADD ANY OPTIONS TO IT
\usepackage{caption} % DO NOT CHANGE THIS AND DO NOT ADD ANY OPTIONS TO IT
\usepackage{algorithm}
\usepackage{algorithmic}
\usepackage{tabularx}
\usepackage{multirow}
\usepackage{amsfonts}

\usepackage{newfloat}
\usepackage{listings}
\DeclareCaptionStyle{ruled}{labelfont=normalfont,labelsep=colon,strut=off} % DO NOT CHANGE THIS
\floatstyle{ruled}
\newfloat{listing}{tb}{lst}{}
\floatname{listing}{Listing}

\usepackage{booktabs}

\title{Diving in Pairs: Probing-Driven Injection for Difference Perception in MLLMs}
\author{
    Yudi Shi\textsuperscript{\rm 1},
    Shangzhe Di\textsuperscript{\rm 1},
    Jiayin Cai\textsuperscript{\rm 2},
    Weidi Xie\textsuperscript{\rm 1,\rm \corresponding}
}
\affiliations{
    \textsuperscript{\rm 1}School of Artificial Intelligence, Shanghai Jiao Tong University, China\\
    \textsuperscript{\rm 2}Xiaohongshu Inc, China\\
    weidi@sjtu.edu.cn\\
    \textbf{\url{https://zhengrongz.github.io/DAVEI/}}
}

\begin{document}

\maketitle

\begin{abstract}
Despite strong general visual understanding, multimodal large language models (MLLMs) remain unreliable at identifying subtle differences between images. We ask whether this failure arises only during reasoning or earlier, from visual representations that do not readily expose the relevant differences. To investigate this question, we introduce a controlled probing framework that measures the strength, coverage, and spatial accessibility of pairwise difference information across frozen visual representations. The probe reveals that difference accessibility depends jointly on the representation and its encoding strategy, and identifies V-JEPA-2.1 as the strongest and most consistent representation tested. Building on this diagnosis, we propose \textbf{DAVEI}~(\textbf{D}ifference-\textbf{A}ware \textbf{V}isual \textbf{E}vidence \textbf{I}njection), a parameter-efficient, encoder-flexible interface that projects and interleaves probing-selected auxiliary features with MLLM's native visual tokens. Using this probing-selected evidence, DAVEI trains only a 21M-parameter projector while preserving Qwen's native single-image pathway. DAVEI improves over Qwen3.5-9B by 11.8 on \textbf{FGVQA} and 7.0 on \textbf{VLM-SubtleBench}. Its gains also extend to \textbf{image-edit ranking} and \textbf{embodied-trajectory selection}, highlighting the potential of difference perception as a reusable primitive for multimodal verification and decision-making.
\end{abstract}


\section{Introduction}

Multimodal large language models (MLLMs) can recognize objects, describe scenes, and answer complex questions about individual images. Yet a capability central to many multimodal decisions remains surprisingly brittle: identifying what changed across images or visual states. MLLMs may overlook a displaced object, confuse an appearance change with an identity change, or fail to determine whether an intended edit or action has actually occurred. Recent fine-grained comparison and multi-image benchmarks repeatedly expose this weakness~\cite{kim2026vlmsubtlebench,kil2024mllmcompbench,wang2025muirbench}.

We refer to this capability as \textbf{difference perception}: identifying and interpreting changes across images or visual states. Its importance extends well beyond comparative visual question answering. An image-edit verifier must compare the source and edited result to determine whether the requested change occurred without unintended modifications; an embodied agent must compare states before and after an action to determine whether the task succeeded; and a ranking system must distinguish candidate outcomes according to how they differ from a desired reference. Although these applications are typically formulated as separate problems, they all require the same intermediate capability: grounding a decision in what changed. This shared requirement is often left implicit. We therefore treat difference perception not as an isolated benchmark task, but as a reusable perceptual primitive for multimodal verification and decision-making.

\begin{figure}[!t]
    \centering
    \includegraphics[width=\columnwidth]{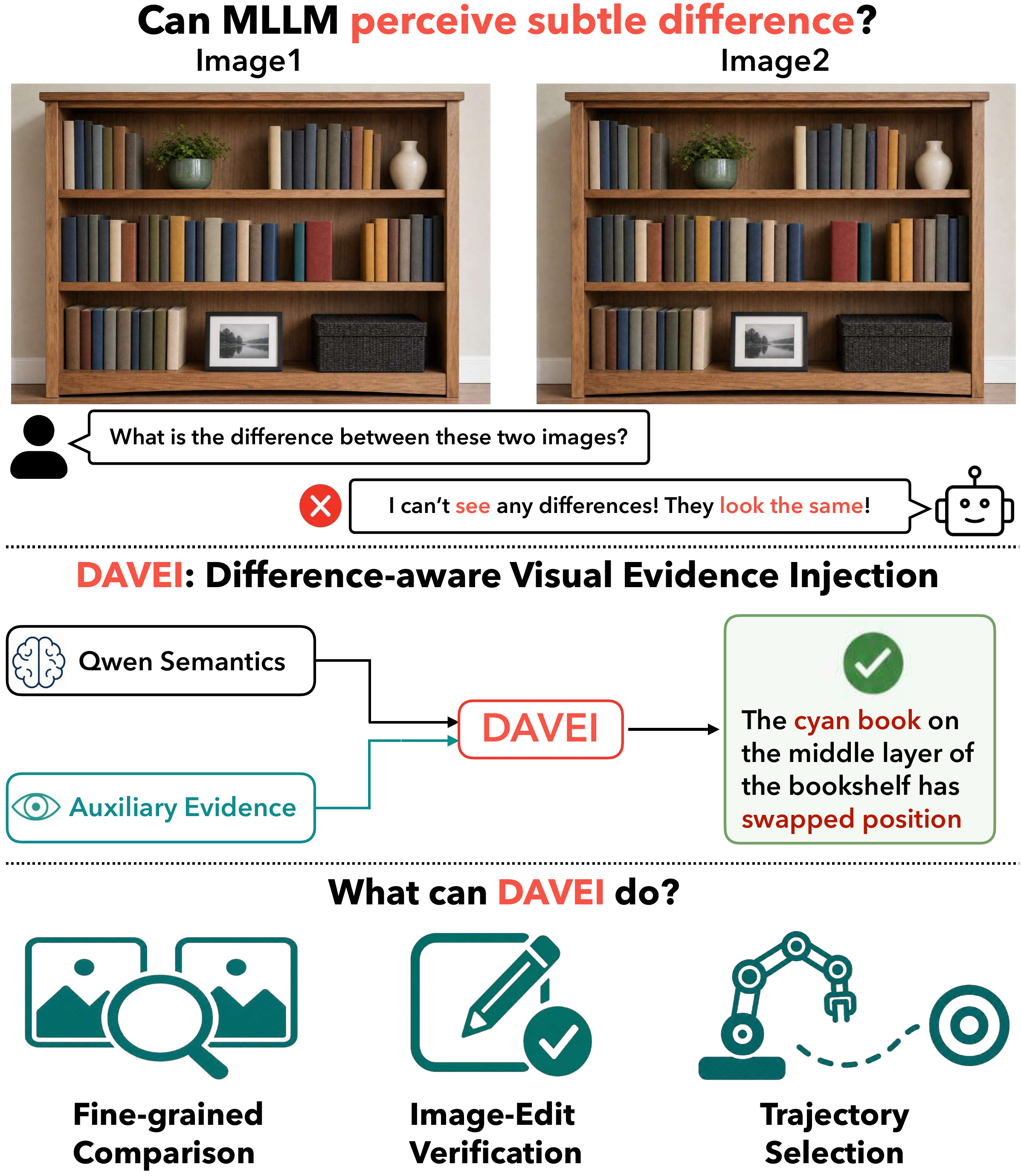}
    \caption{DAVEI injects auxiliary visual evidence to expose subtle differences that are difficult to recover from native MLLM features.}
    \label{fig:teaser}
\end{figure}

This broader role makes failures in difference perception consequential: if the relevant change is not accessible in visual representation, downstream reasoning cannot reliably verify an outcome or select an action. Existing explanations often emphasize the difficulty of reasoning across multiple images. We examine an earlier possibility: the visual representations supplied to the language model may not readily expose the relevant differences. In a typical MLLM, each image is encoded independently, leaving the language model to establish cross-image correspondences and recover differences from visual tokens. This raises our central question: to what extent do failures in difference perception originate in visual representation before language reasoning begins?

We investigate this question through controlled probing. Our taxonomy crosses the \textbf{scope} of a difference (local or global) with its \textbf{type} (physical, semantic, or relational), yielding six categories. Using intervention-controlled image pairs and a lightweight readout, we compare image encoders, MLLM visual features, and video encoders in terms of average accuracy, category coverage, and spatial accessibility.

The probe shows that difference accessibility depends on both the representation and its encoding strategy: standard image encoders and the native MLLM visual pathway expose different categories unevenly, while joint, pair-conditioned encoding can improve both coverage and spatial accessibility when combined with a suitable representation. For example, jointly encoded V-JEPA features achieve 0.96 mean difference-category accuracy, 0.85 accuracy in the weakest category, and 0.93 IoU, whereas the next-best tested representation reaches 0.78 mean accuracy, 0.47 weakest-category accuracy, and 0.82 IoU. These results motivate probing as a principled mechanism for selecting auxiliary visual evidence.

This finding motivates a representation-first strategy: complementing native visual tokens with auxiliary evidence selected through controlled probing for its accessibility to pairwise differences. We therefore introduce \textbf{DAVEI} (\textbf{D}ifference-\textbf{A}ware \textbf{V}isual \textbf{E}vidence \textbf{I}njection), a parameter-efficient, encoder-flexible interface that projects probing-selected auxiliary visual features into the language-model embedding space while preserving the native visual pathway. DAVEI trains only a lightweight projector, leaving both the MLLM and auxiliary encoder frozen. The auxiliary branch is activated only for multi-image inputs, preserving the MLLM's native single-image pathway by construction.

Using the representation selected by controlled probing, DAVEI transfers the diagnostic advantage beyond the synthetic setting. It improves Qwen3.5-9B by 11.8 on FGVQA and 7.0 on VLM-SubtleBench, with gains across all six difference categories. More importantly, the same interface improves image-edit ranking and embodied-trajectory selection---tasks with different outputs but the same need to identify goal-relevant changes. This breadth supports our view of difference perception as a reusable intermediate capability for multimodal verification and decision-making. Ablations further isolate benefits from representation choice, joint encoding, and sample-matched evidence beyond those provided by additional tokens and generic task adaptation.

Together, these findings suggest that exposing relevant differences is a shared representational requirement across multimodal comparison, verification, and selection.
Our contributions are threefold:
\begin{itemize}
    \item  \textbf{A representational diagnosis of difference perception}. We introduce a controlled framework that probes the strength, coverage, and spatial accessibility of difference information across frozen visual representations.
    \item \textbf{A probing-guided visual-evidence injection method}. We propose DAVEI, a parameter-efficient, encoder-flexible interface that complements an MLLM's native visual tokens with auxiliary features selected through controlled probing for their accessibility to pairwise differences. DAVEI trains only a lightweight projector while keeping the MLLM and auxiliary encoder frozen and preserving the MLLM's native single-image pathway.
    \item \textbf{Evidence for difference perception as a cross-task primitive}. We demonstrate consistent gains across fine-grained visual comparison, image-edit verification, and embodied-trajectory selection, showing that a representation selected through controlled probing benefits tasks with distinct outputs but a shared need to interpret change.
\end{itemize}

\section{Related Work}

\paragraph{Single- and multi-image MLLMs.}
Modern MLLMs connect pretrained visual encoders to language models and achieve broad visual instruction-following ability~\cite{bai2025qwen25vl,li2024llavaonevision,qwen2026qwen35}. Interleaved architectures and multi-image instruction tuning further support co-reference, comparison, and temporal reasoning across images~\cite{jiang2024mantis,shi2025aotd,shi2026weaver}. Nevertheless, multi-image benchmarks continue to reveal a substantial gap between accepting multiple images and reasoning reliably across them~\cite{wang2025muirbench,kil2024mllmcompbench}. These efforts improve or evaluate multi-image behavior at the output level; our work instead examines whether the visual representations supplied to the language model expose the difference evidence required for reliable comparison.

\paragraph{Difference perception and visual comparison.}
Change captioning established paired-image tasks that localize and describe semantic changes while suppressing irrelevant variation~\cite{park2019robustchange}; subsequent work extended this setting to multiple simultaneous changes~\cite{qiu2021mccformers} and broader real and synthetic scenes~\cite{jhamtani2018spotdiff,jiao2025imgdiff,liu2025omnidiff,di2025difftell, sachdeva2023change,sachdeva2023change3D}. Recent comparative QA benchmarks expose related weaknesses in instance discrimination and subtle cross-image reasoning~\cite{marsili2025same,kim2026vlmsubtlebench}. Rather than optimizing for a particular comparison output, we probe how consistently frozen representations expose difference evidence across categories, then test whether the selected representation benefits natural-image comparison and verification.

\paragraph{Parameter-efficient visual augmentation for MLLMs.}
Some parameter-efficient methods adapt foundation models through small trainable modules such as LoRA~\cite{hu2022lora} and SVE~\cite{wang2026stateful}. More closely related, LION injects multi-level visual knowledge into an MLLM~\cite{chen2024lion}, while VCoder augments a frozen MLLM with specialist encoders for segmentation and depth evidence~\cite{jain2024vcoder}. DAVEI differs in both source and scope: controlled probing selects its auxiliary representation, joint encoding makes the injected evidence pair-conditioned, and a single projector transfers this evidence while both backbones and the native single-image path remain unchanged.

\begin{table}[t]
\centering
{\small
\setlength{\tabcolsep}{2.3pt}
\begin{tabular}{lll}
\toprule
Cell & Real-world notion & Synthetic operation \\
\midrule
L$\times$P & color, size, texture & color / size \\
L$\times$S & identity, state, action & shape type \\
L$\times$R & position, existence, count & add / remove / swap \\
G$\times$P & lighting, tone, quality & brightness / hue / vignette \\
G$\times$S & style, scene meaning & stripe orientation \\
G$\times$R & viewpoint, layout & zoom / pan / rotate \\
\bottomrule
\end{tabular}\par}
\caption{Difference taxonomy definition. L/G denote local/global; P/S/R denote physical/semantic/relational.}
\label{tab:taxonomy}
\end{table}

\section{Probing Difference Perception}

We first examine which frozen visual representations make different
forms of visual change accessible to a lightweight readout. Using the
same probe across encoder families allows us to compare both average
performance and coverage across difference categories.

\paragraph{Taxonomy and diagnostic data.}
We organize differences along two axes: \emph{scope}, which is either
local or global, and \emph{type}, which is physical, semantic, or
relational. Their combination defines the six diagnostic cells
in Table~\ref{tab:taxonomy}. To isolate these factors, we generate
pairs of primitive-object scenes containing exactly one controlled
change. The dataset contains 6,000 training and 3,000 test pairs,
balanced across the six cells. Although deliberately simplified, this
intervention-controlled setting avoids the entangled changes common
in natural images and measures how clearly each frozen representation
separates the six categories. Generator and dataset details are
provided in the \textbf{supplementary material}.

\paragraph{Probing protocol.}
All encoders remain frozen and are evaluated under a common input and
readout protocol.
For each image pair $(I_1,I_2)$, we mean-pool the
image-aligned output tokens into $f_1$ and $f_2$.
We then construct the same comparison feature by concatenation, {\em i.e.}, $[f_1;f_2;f_1-f_2;f_1\odot f_2]$. This deliberately expressive input exposes complementary comparison cues:
$f_1$ and $f_2$ retain image-specific content, $f_1-f_2$ makes signed feature differences explicit, and $f_1\odot f_2$ captures dimension-wise interactions.
We train the same two-layer MLP, with an identical optimization protocol, to classify the pair into one of the taxonomy cells. Classification accuracy therefore measures how readily a lightweight readout can recover the difference category.

We separately evaluate spatial accessibility using another two-layer binary probe over aligned patch features. The probe predicts patch-level difference masks, and we report IoU against masks derived from GT synthetic interventions.

\begin{table}[t]
\centering
{\small
\setlength{\tabcolsep}{1.5pt}
\begin{tabular}{lcccccccc}
\toprule
 & LP & LS & LR & GP & GS & GR & AVG & IoU \\
\midrule
\multicolumn{9}{l}{\textit{Image Encoder}} \\
CLIP          & 0.64 & 0.58 & 0.60 & 0.82 & 0.71 & 0.49 & 0.64 & 0.64\\
SigLIP2  & 0.70 & 0.78 & 0.57 & 0.74 & 0.73 & 0.52 & 0.67 & 0.67\\
DINOv3      & 0.58 & 0.53 & 0.59 & 0.72 & 0.66 & 0.52 & 0.60 & 0.58\\
MAE                 & 0.34 & 0.61 & 0.52 & 0.77 & 0.85 & 0.37 & 0.58 & 0.69\\
\midrule
\multicolumn{9}{l}{\textit{MLLM Encoder}} \\
Qwen3.5-Pre & 0.30 & 0.46 & 0.38 & 0.72 & 0.66 & 0.44 & 0.49 & 0.39\\
Qwen3.5-Post  & 0.42 & 0.55 & 0.56 & 0.72 & 0.82 & 0.49 & 0.59 & 0.57\\
Qwen3.5-LLM  & 0.47 & 0.37 & 0.35 & 0.68 & 0.72 & 0.42 & 0.50 & 0.50\\
\midrule
\multicolumn{9}{l}{\textit{Video Encoder}} \\
VideoMAEv2 & 0.66 & 0.07 & 0.40 & 0.45 & 0.79 & 0.33 & 0.45 & 0.65\\
VideoMAEv2-Pair       & 0.44 & 0.38 & 0.11 & 0.72 & 0.87 & 0.32 & 0.47 & 0.69\\
InternVideo-N & 0.51 & 0.38 & 0.48 & 0.71 & 0.71 & 0.40 & 0.53 & 0.75\\
InternVideo-N-Pair & 0.47 & 0.70 & 0.70 & 0.88 & 0.95 & 0.97 & 0.78 & 0.82\\
V-JEPA 2.1 & 0.73 & 0.57 & 0.66 & 0.79 & 0.83 & 0.49 & 0.68 & 0.80\\
V-JEPA 2.1-Pair         & \textbf{0.85} & \textbf{0.97} & \textbf{0.96} & \textbf{0.96} & \textbf{1.00} & \textbf{0.99} & \textbf{0.96} & \textbf{0.93}\\
\bottomrule
\end{tabular}\par}
\caption{Per-cell and mean accuracy (AVG) for six-way difference-category classification, together with difference-region localization IoU, at $336\times336$. Cell abbreviations follow Table~\ref{tab:taxonomy}; ``Pair'' denotes joint pseudo-video encoding, and bold marks the best result.}
\label{tab:probing}
\end{table}

\begin{figure*}[t]
    \centering
    \includegraphics[width=\textwidth]{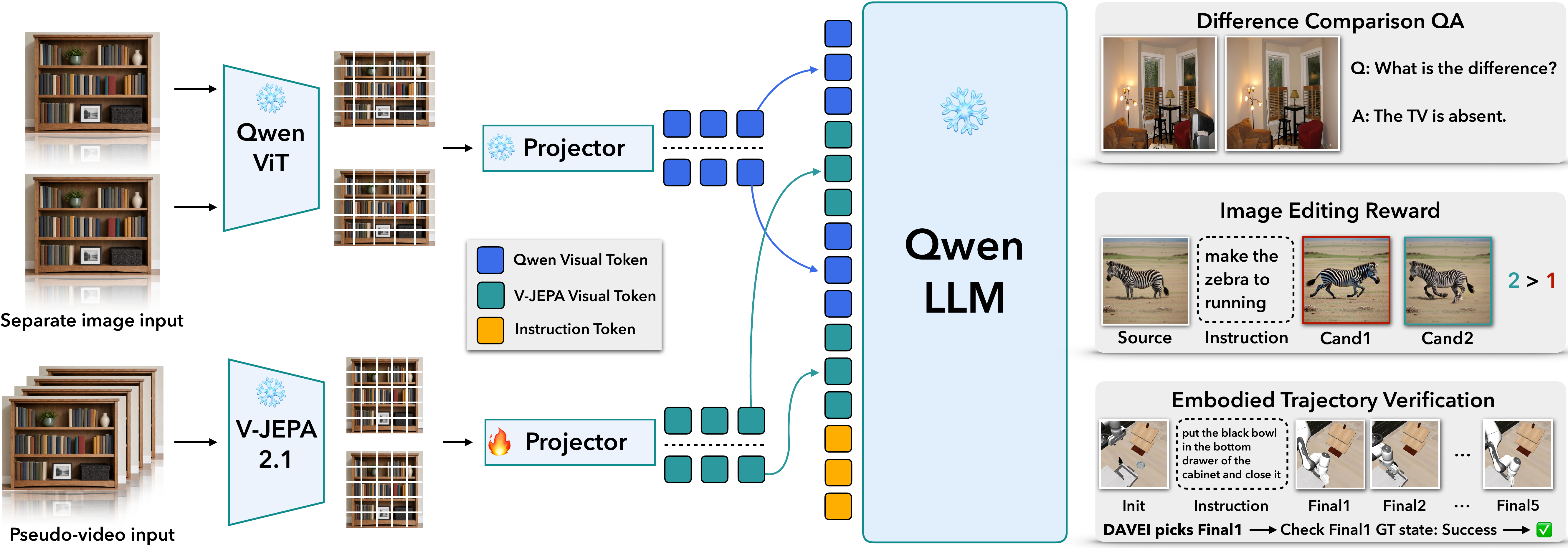}
    \caption{DAVEI interleaves native MLLM visual tokens with projected auxiliary features. In our probing-guided instantiation, native Qwen3.5 tokens are combined with jointly encoded V-JEPA 2.1 tokens for downstream tasks. Snowflakes and flames denote frozen and trainable modules, respectively.}
    \label{fig:davei_architecture}
\end{figure*}

For video encoders, we compare \emph{separate} encoding, in which the
images are processed independently, with \emph{joint} encoding, in
which they form an ordered pseudo-video. In the joint setting, each
image-aligned token block can incorporate information from the other
image, allowing us to test whether frozen cross-image interaction makes
differences more accessible. Input processing, positional adaptation,
mask construction, and other details are provided in the supplementary material.

\paragraph{Compared representations.}
We evaluate image encoders CLIP~\cite{radford2021clip},
SigLIP2~\cite{tschannen2025siglip2},
DINOv3~\cite{simeoni2025dinov3}, and MAE~\cite{he2022mae}, together
with video encoders VideoMAEv2~\cite{wang2023videomaev2},
InternVideo-Next~\cite{wang2026internvideonext}, and V-JEPA
2.1~\cite{murlabadia2026vjepa21}. We also probe Qwen3.5-9B
\cite{qwen2026qwen35} before its patch merger, after the merger, and
at the final-layer visual-token positions, denoted
\textbf{Qwen3.5-Pre}, \textbf{Qwen3.5-Post}, and
\textbf{Qwen3.5-LLM}, respectively.

\paragraph{Results.}
Table~\ref{tab:probing} reveals three main findings.
(i) image encoders and native MLLM representations expose difference categories unevenly, indicating that relevant comparison evidence is not uniformly
accessible.
(ii) cross-image interaction alone is insufficient:
joint encoding substantially benefits InternVideo-Next and V-JEPA 2.1, but not VideoMAEv2.
(iii) jointly encoded V-JEPA 2.1 provides the strongest and most consistent representation, achieving 0.96 mean classification accuracy, 0.85 worst-cell accuracy, and 0.93 localization IoU. The next-best representation achieves 0.78 mean accuracy, 0.47 worst-cell accuracy, and 0.82 IoU.

These results identify joint V-JEPA as a source of pair-conditioned features with broad categorical and spatial accessibility. We next ask whether this probing advantage can be transferred to an MLLM and generalize beyond controlled  synthetic differences.

\section{Difference-Aware Visual Evidence Injection}
\label{sec:davei}

We introduce DAVEI, a parameter-efficient, encoder-flexible interface that projects probing-selected auxiliary visual features into the language-model embedding space and interleaves them with native visual tokens. DAVEI trains only the projector while keeping the MLLM and auxiliary encoder frozen and preserving the native single-image pathway. Guided by our probing results, we instantiate DAVEI with joint V-JEPA 2.1 and Qwen3.5-9B; the following describes this implementation.

\paragraph{Architecture.}
Given a collection of images $(I_1,\ldots,I_n)$, the native
MLLM visual encoder independently produces
\[
Q_i=\phi_{\mathrm{qwen}}(I_i), \qquad i=\{1,\ldots,n\}.
\]
In parallel, DAVEI constructs a pseudo-video by repeating each image
$\tau$ times, where $\tau$ is the temporal tubelet size of the V-JEPA
tokenizer:
\[
\mathcal{V}(I_1,\ldots,I_n)=
[\underbrace{I_1,\ldots,I_1}_{\tau},\ldots,
 \underbrace{I_n,\ldots,I_n}_{\tau}].
\]
Repetition ensures that each temporal tubelet contains replicas of a
single image, preventing the 3D patch embedding from mixing adjacent
images. For V-JEPA 2.1, $\tau=2$.

The V-JEPA encoder jointly processes the pseudo-video:
\[
(Z_1,\ldots,Z_n)
=\phi_{\mathrm{vjepa}}\!\left(\mathcal{V}(I_1,\ldots,I_n)\right),
\qquad
Z_i\in\mathbb{R}^{T\times d_v},
\]
$T$ is the number of spatial tokens and $d_v$ is the V-JEPA
feature dimension. A two-layer MLP projects each image-aligned token
block into the language-model embedding space:
\[
V_i=\mathrm{proj}_{\theta}(Z_i)\in\mathbb{R}^{T\times d_l}.
\]
The frozen language model receives the interleaved sequence
\[
\mathcal{T}(I_1,\ldots,I_n)
=[Q_1,V_1,\ldots,Q_n,V_n].
\]
This interface places each image's native semantic tokens alongside V-JEPA features, exposing both image content and cross-image difference information to the language model.

\begin{table*}[t]
\centering
{\small
\setlength{\tabcolsep}{1.3pt}
\begin{tabularx}{\textwidth}{l *{3}{>{\centering\arraybackslash}X} | *{3}{>{\centering\arraybackslash}X} | *{3}{>{\centering\arraybackslash}X} | *{3}{>{\centering\arraybackslash}X} | *{3}{>{\centering\arraybackslash}X} | *{3}{>{\centering\arraybackslash}X} | c}
\toprule
 & \multicolumn{3}{c|}{\textsc{Twin-Eval}}
  & \multicolumn{3}{c|}{\textsc{Ilias}}
  & \multicolumn{3}{c|}{\textsc{Landmarks}}
  & \multicolumn{3}{c|}{\textsc{Met}}
  & \multicolumn{3}{c|}{\textsc{Cub}}
  & \multicolumn{3}{c|}{\textsc{Inquire}}& \\
 & P & M & T & P & M & T & P & M & T & P & M & T & P & M & T & P & M & T & \textsc{Mean} \\
\midrule
\multicolumn{20}{l}{\textit{Proprietary VLMs}} \\
GPT4o             & 92.2 & 71.2 & 81.7 & 95.0 & 95.5 & 95.3 & 87.3 & 74.7 & 81.0 & 86.3 & 72.9 & 79.6 & 91.7 & 86.0 & 88.9 & 94.3 & 86.3 & 90.3 & 86.1\\
Gemini 2.5 Flash  & 89.2 & 68.1 & 78.6 & 92.2 & 90.5 & 91.4 & 85.4 & 77.0 & 81.2 & 82.6 & 71.9 & 77.3 & 84.1 & 77.9 & 81.0 & 88.3 & 79.4 & 83.9 & 82.2 \\
\midrule
\multicolumn{20}{l}{\textit{Open-Source VLMs}} \\
PerceptionLM 3B~\cite{cho2025perceptionlm} & 46.9 & 25.2 & 36.1 & 49.6 & 25.0 & 37.3 & 51.5 & 25.7 & 38.6 & 50.4 & 26.1 & 38.3 & 49.6 & 24.9 & 37.3 & 52.1 & 26.1 & 39.1 & 37.8 \\
Moondream 2 2B~\cite{moondream2024} & 64.5 & 30.0 & 47.3 & 58.7 & 30.3 & 44.5 & 59.8 & 25.2 & 42.5 & 84.3 & 27.0 & 55.7 & 50.6 & 43.3 & 47.0 & 51.9 & 25.1 & 38.5 & 45.9 \\
Gemma3 4B~\cite{gemmateam2025gemma3} & 68.1 & 39.5 & 53.8 & 88.4 & 46.5 & 67.5 & 91.2 & 55.2 & 73.2 & 87.9 & 57.5 & 72.7 & 91.2 & 55.2 & 73.2 & 90.0 & 48.7 & 69.4 & 68.7 \\
SmolVLM2 2.2B~\cite{marafioti2025smolvlm} & 54.7 & 25.1 & 39.9 & 52.2 & 29.7 & 41.0 & 54.1 & 29.6 & 41.9 & 73.9 & 27.9 & 50.9 & 81.5 & 35.0 & 58.3 & 73.0 & 25.7 & 49.4 & 46.9 \\
InternVL3.5-8B~\cite{wang2025internvl35} & 82.7 & 56.5 & 69.6 & 85.0 & 68.5 & 76.8 & 77.5 & 57.6 & 67.6 & 75.7 & 56.7 & 66.2 & 84.5 & 61.9 & 73.2 & 83.7 & 56.5 & 72.3 & 70.9 \\
TWIN-3B~\cite{marsili2025same} & 88.9 & 45.7 & 67.3 & 79.9 & 43.7 & 61.8 & 80.8 & 34.9 & 57.9 & 85.4 & 46.5 & 66.0 & 92.5 & 57.7 & 75.1 & 92.7 & 54.6 & 73.7 & 67.0 \\
\midrule
\multicolumn{20}{l}{\textit{Direct Comparisons}} \\
Qwen3.5-9B     & 89.3 & 60.4 & 74.9 & 81.5 & 66.3 & 73.9 & 87.3 & 65.1 & 76.2 & 84.2 & 66.3 & 75.3 & 90.3 & 69.3 & 79.8 & 89.6 & 59.9 & 74.8 & 75.8 \\
DAVEI~(Based on Qwen3.5-9B)     & \textbf{89.5} & \textbf{74.8} & \textbf{82.2} & \textbf{96.6} & \textbf{91.9} & \textbf{94.3} & \textbf{94.3} & \textbf{74.9} & \textbf{84.6} & \textbf{87.7} & \textbf{81.9} & \textbf{84.8} & \textbf{92.6} & \textbf{86.9} & \textbf{89.8} & \textbf{92.3} & \textbf{87.2} & \textbf{89.8} & \textbf{87.6} \\
\bottomrule
\end{tabularx}\par}
\caption{FGVQA accuracy (\%). P, M, and T denote Pair, Multi, and Total; Mean averages the six Total scores.}
\label{tab:main_results}
\end{table*}

\paragraph{Inference.}
For single-image inputs, DAVEI retains Qwen's native visual pathway
without inserting V-JEPA tokens, preserving its original single-image
behavior by construction. For multi-image inputs, the V-JEPA branch
jointly encodes all images, and the resulting features are interleaved
with Qwen's native visual tokens as defined above. The same frozen
language model generates the output in both settings.

\paragraph{Training.}
DAVEI is trained in a prompt-conditioned, multi-task stage on
difference-oriented QA and visual verification. Task-specific system
prompts instruct the model to either answer a comparison question or
evaluate whether a candidate outcome satisfies the given instruction.
All tasks use the same interleaved visual interface and standard
autoregressive language-modeling objective. Only the projector
$\mathrm{proj}_{\theta}$ is optimized;
the V-JEPA encoder, native visual pathway, and language model remain frozen.

Training contains roughly 142K image-pair examples:
103K difference-oriented QA examples spanning fine-grained comparison,
spatiotemporal change, anomaly inspection, and controlled synthetic
differences; and 39K verification examples, comprising 13K image-edit
comparisons and 26K embodied state transitions. We use only official
training splits when available; datasets without training splits are
reserved for evaluation. All ablations share the same data, prompts,
optimization schedule, and model-selection protocol. Source-level
statistics, prompt templates, and optimization details are provided
in the supplementary material.

\section{Experiments}

\paragraph{Setup.}
Our evaluation traces the central hypothesis from controlled probing to natural-image comparison and downstream verification. We first test whether the representational advantage observed on synthetic differences transfers to natural images, and whether the gains extend across all taxonomy cells. We then evaluate the same interface on image-edit and embodied-trajectory verification. Unless otherwise specified, DAVEI combines frozen Qwen3.5-9B and V-JEPA 2.1 ViT-L/16 backbones and trains only a 21M-parameter projector.

\paragraph{Benchmarks.}
\textbf{FGVQA}~\cite{marsili2025same} evaluates pairwise identity matching and reference-based counting across six fine-grained domains, while \textbf{VLM-SubtleBench}~\cite{kim2026vlmsubtlebench} evaluates subtle pairwise differences across ten categories. \textbf{EditReward-Bench}~\cite{wu2025editreward} measures agreement
with human rankings of edited-image candidates.
On \textbf{LIBERO-Plus}~\cite{fei2025liberoplus}, the model selects among five ImageWAM trajectories generated from the same task and initial state, and we report the execution success of the selected trajectory. We further use \textbf{BLINK}~\cite{fu2024blink} to evaluate
out-of-distribution visual perception and multi-image reasoning, and \textbf{MMStar} and \textbf{MMBench}~ \cite{chen2024mmstar,liu2023mmbench} to assess retention of general multimodal capabilities. Dataset statistics and evaluation protocols are provided in supplementary material.

\paragraph{Baselines.}
For visual comparison, we include the proprietary and open-source MLLMs reported on FGVQA and VLM-SubtleBench, using Qwen3.5-9B as the direct backbone baseline. For image-edit verification, we compare with general-purpose MLLMs and the specialized EditReward model. For embodied verification, selectors rank the same five ImageWAM-generated trajectories~\cite{zhang2026imagewam}; ImageWAM is
the single-rollout baseline, Random and Oracle bound selection, and Qwen3.5-9B is the direct verifier.

\paragraph{Fine-grained visual QA.}
Table~\ref{tab:main_results} tests whether the advantage identified by controlled probing transfers to natural-image comparison. FGVQA includes both pairwise matching and multi-image reference-candidate comparison, progressing from atomic comparison to repeated discrimination among visually similar candidates. DAVEI improves the Qwen3.5-9B backbone from 75.8\% to 87.6\% mean accuracy, and outperforms the strongest proprietary baseline reported in the table. Gains are largest in the multi-image setting, indicating that pair-conditioned features are particularly effective when success requires repeated cross-image discrimination against a shared reference.

\begin{table*}[t]
\centering
{\small
\begin{tabular}{l | cccccccccc | c}
\toprule
Model & AT & ST & EM & TM & SP & EX & QN & QL & VP & AC & AVG \\
\midrule
\multicolumn{12}{l}{\textit{Proprietary}} \\
\quad GPT-5-main         & 72.9 & 78.4 & 92.7 & 53.6 & 50.1 & 75.4 & 72.6 & 84.5 & 57.5 & 83.6 & 71.3 \\
\quad GPT-5-thinking     & 83.6 & 80.7 & 93.1 & 60.2 & 59.9 & 85.4 & 79.9 & 84.8 & 68.5 & 84.9 & 77.8 \\
\quad Claude-sonnet-4    & 48.9 & 64.7 & 83.3 & 49.3 & 48.7 & 87.5 & 63.1 & 70.8 & 53.5 & 66.3 & 62.6 \\
\quad Gemini-2.5-pro     & 55.3 & 76.4 & 89.8 & 57.6 & 44.8 & 79.9 & 68.0 & 84.8 & 60.3 & 76.8 & 68.2 \\
\midrule
\multicolumn{12}{l}{\textit{Open-source}} \\
\quad LLaVA-NeXT-7B~\cite{liu2024llavanext} & 37.0 & 51.3 & 51.8 & 47.4 & 37.3 & 25.6 & 49.5 & 48.0 & 43.7 & 46.9 & 43.6 \\
\quad LLaVA-OneVision-7B~\cite{li2024llavaonevision} & 41.6 & 56.8 & 73.9 & 48.7 & 35.5 & 44.2 & 54.9 & 62.7 & 49.1 & 60.5 & 52.0 \\
\quad Qwen2.5-VL-7B~\cite{bai2025qwen25vl} & 46.5 & 63.7 & 87.8 & 50.2 & 39.5 & 73.8 & 58.0 & 70.9 & 47.5 & 69.3 & 59.4 \\
\quad Qwen2.5-VL-32B~\cite{bai2025qwen25vl}     & 48.3 & 64.0 & 85.3 & 50.4 & 43.6 & 84.2 & 67.5 & 72.5 & 47.4 & 72.0 & 62.2 \\
\quad Qwen2.5-VL-72B~\cite{bai2025qwen25vl}     & 53.9 & 68.9 & 85.9 & 49.9 & 47.8 & 81.7 & 67.7 & 78.4 & 56.2 & 74.1 & 65.4 \\
\midrule
\quad Qwen3.5-9B     & 59.1 & 71.9 & 90.3 & 51.4 & 46.8 & 75.4 & 67.4 & 86.9 & 57.7 & 76.3 & 67.3 \\
\quad DAVEI~(Based on Qwen3.5-9B)     & \textbf{76.4} & \textbf{74.8} & \textbf{92.8} & \textbf{54.1} & \textbf{53.3} & \textbf{90.9} & \textbf{76.8} & \textbf{89.5} & \textbf{61.3} & \textbf{80.0} & \textbf{74.3} \\
\bottomrule
\end{tabular}\par}
\caption{VLM-SubtleBench accuracy (\%). Columns denote attribute (AT), state (ST), emotion (EM), temporal (TM), spatial (SP), existence (EX), quantity (QN), quality (QL), viewpoint (VP), and action (AC); AVG reports accuracy over all examples.
}
\label{tab:benchmark}
\end{table*}

\begin{table}[t]
\centering
{\small
\begin{tabular}{lcccc}
\toprule
Method & K=2 & K=3 & K=4 & Overall \\
\midrule
\multicolumn{5}{l}{\textit{Proprietary Models}} \\
GPT-4o & 45.69 & 27.33 & 7.31 & 26.12 \\
GPT-5 & 57.53 & 38.51 & \textbf{12.84} & 35.56 \\
Gemini-2.5-Flash & 58.61 & \textbf{39.86} & 12.16 & 36.13 \\
\midrule
\multicolumn{5}{l}{\textit{Open-Source VLMs}} \\
Qwen2.5-VL-7B & 52.69 & 24.67 & 3.38 & 26.01 \\
Qwen2.5-VL-32B & 50.54 & 25.27 & 4.05 & 25.78 \\
Qwen3.5-9B & 54.89 & 29.33 & 6.76 & 29.47 \\
EditReward & 56.99 & 36.00 & 10.81 & 33.83 \\
DAVEI & \textbf{63.91} & 39.33 & 9.46 & \textbf{36.66} \\
\bottomrule
\end{tabular}\par}
\caption{EditReward-Bench ranking accuracy (\%) across candidate-set sizes $K\in\{2,3,4\}$.}
\label{tab:editreward}
\end{table}

\begin{figure*}[t]
    \centering
    \includegraphics[width=0.495\textwidth]{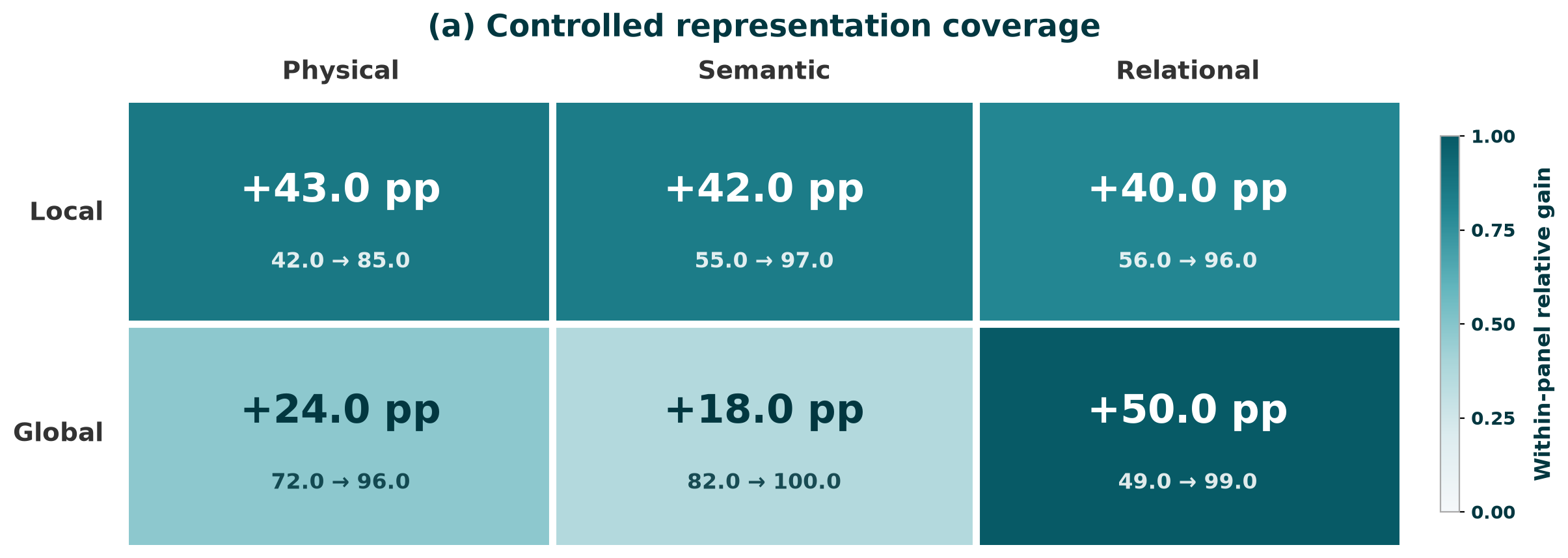}\hfill%
    \includegraphics[width=0.495\textwidth]{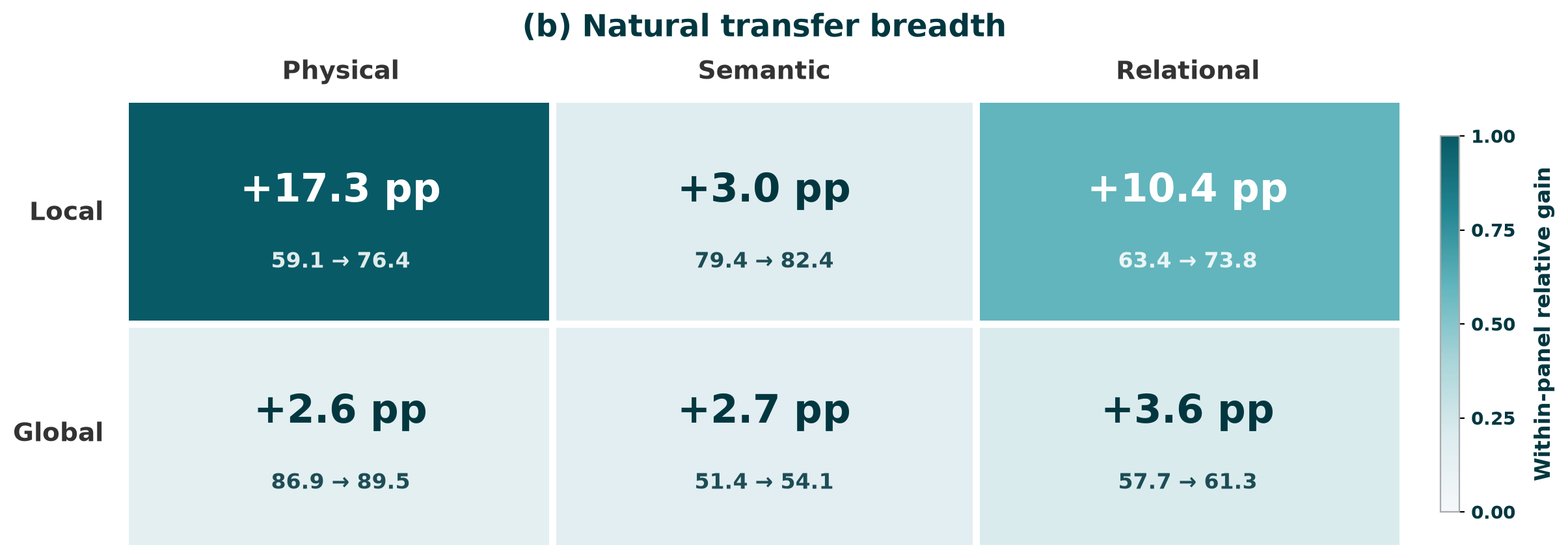}%
    \caption{Accuracy gains over Qwen3.5 by taxonomy cell on the synthetic probe (left) and VLM-SubtleBench (right). Colors are normalized per panel; cells show gain and before$\rightarrow$after accuracy.}
    \label{fig:taxonomy_transfer}
\end{figure*}

\paragraph{Subtle visual recognition.}
Table~\ref{tab:benchmark} evaluates the model across ten categories in VLM-SubtleBench. DAVEI improves Qwen3.5 from 67.3\% to
74.3\% average accuracy, narrowing the gap to the strongest proprietary model. Gains are largest for difference-sensitive categories such as attribute, existence, spatial layout, temporal state, where answering requires identifying what changed across the image pair.

\paragraph{From probing coverage to transfer breadth.}
To directly connect controlled probing with natural-image performance, we map VLM-SubtleBench questions to the same six-cell taxonomy. Figure~\ref{fig:taxonomy_transfer} shows gains in all six cells, from $+2.6$ in the weakest cell to $+17.3$ and $+10.4$ for Local$\times$Physical and Local$\times$Relational, respectively. This breadth connects controlled representational coverage to natural, language-conditioned comparison rather than a single difference type.

\paragraph{Verification for image editing.}
EditReward-Bench evaluates whether a model can rank edited candidates by comparing each with the source image and requested edit (Table~\ref{tab:editreward}). DAVEI achieves the best overall accuracy of 36.66\%, outperforming both Qwen3.5-9B (29.47\%) and the specialized
EditReward model (33.83\%). The gains are largest for two- and three-candidate rankings, showing that difference perception supports
verification of whether an intended edit was achieved without introducing unwanted changes.

\paragraph{Verification for embodied manipulation.}
We next examine whether DAVEI can support embodied decision-making (Table~\ref{tab:libero}). For each task and initial state, ImageWAM generates five trajectories that differ only in sampling seed; the verifier selects one by comparing its visual state transition with the instruction. DAVEI raises average execution success from 83.8\% with Qwen3.5-9B to 87.0\%, approaching the Oracle at 89.6\%. Thus, without directly controlling the robot, DAVEI converts visual transition evidence into a selection signal over candidate actions, extending difference perception from visual verification to
embodied decision-making.

\begin{table}[t]
\centering
{\small
\setlength{\tabcolsep}{2.8pt}
\begin{tabular}{lcccccccc}
\toprule
Method & CV & RI & LI & LC & BG & SN & OL & Avg \\
\midrule
ImageWAM
& 80.8 & 50.3 & 91.4 & 98.1 & 85.5 & 93.8 & 80.5 & 83.1 \\
\midrule
\multicolumn{9}{l}{\textit{$N=5$}} \\
Random & 79.6 & 49.8 & 90.2 & 96.5 & 85.8 & 94.6 & 82.2 & 82.7\\
Oracle & 90.2 & 58.3 & 93.7 & 100.0 & 96.5 & 99.7 & 88.7 & 89.6\\
Qwen3.5 & 81.0 & 52.5 & 92.4 & 95.6 & 85.8 & 93.9 & 84.5 & 83.8\\
DAVEI & 85.2 & 55.4 & 92.7 & 100.0 & 91.2 & 97.4 & 87.3 & 87.0 \\
\bottomrule
\end{tabular}\par}
\caption{LIBERO-Plus success (\%). Columns cover camera (CV), robot initialization (RI), language (LI), lighting (LC), background (BG), sensor noise (SN), and object layout (OL). $N=5$ selects among five ImageWAM rollouts.}
\label{tab:libero}
\end{table}

\paragraph{Ablation studies.}
We examine three questions: whether probing identifies the most effective auxiliary representation, whether DAVEI benefits from evidence matched to the current image pair, and whether projector-only training provides an effective parameter-efficient intervention.

\begin{figure*}[t]
    \centering
    \includegraphics[width=0.495\textwidth]{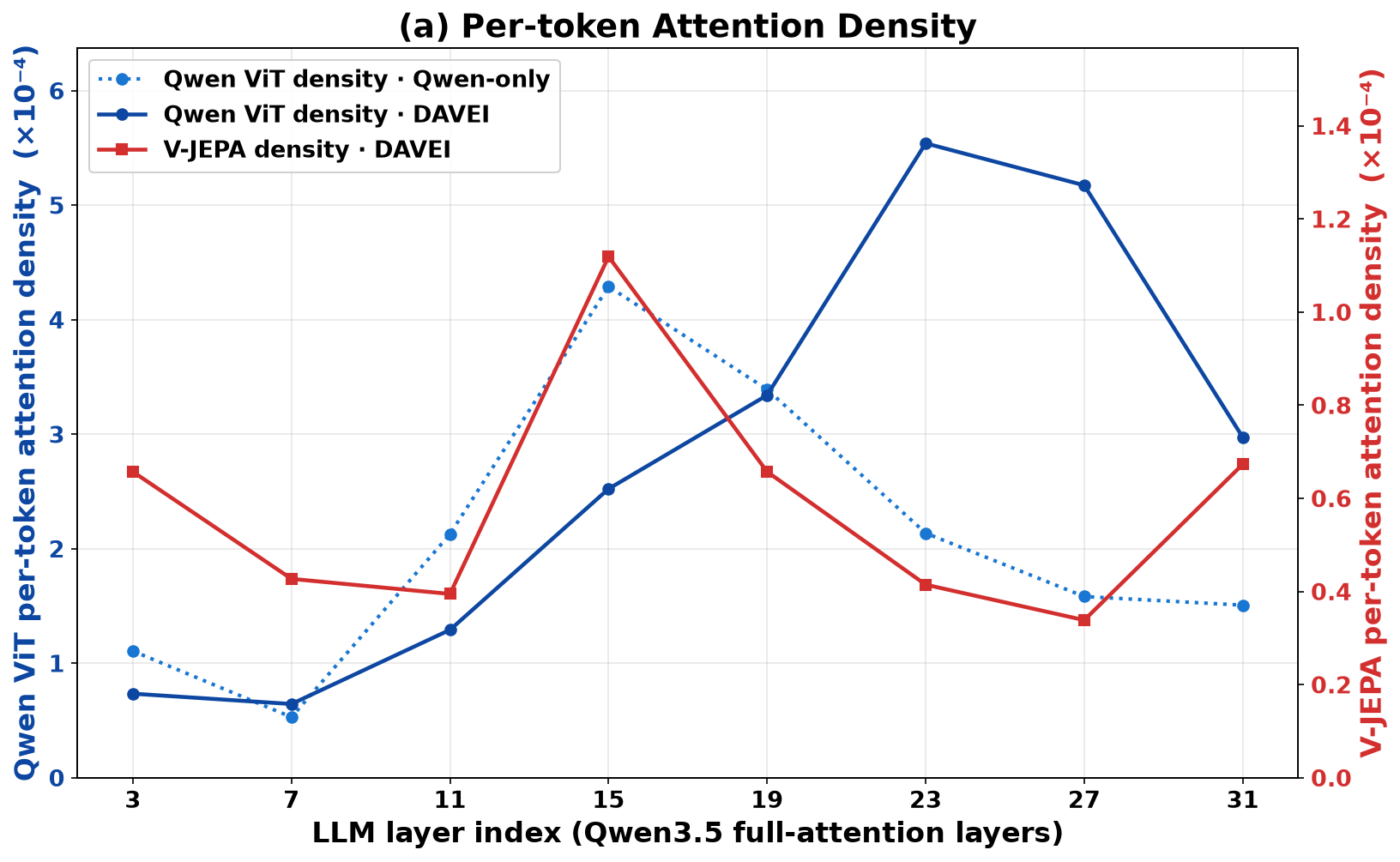}\hfill%
    \includegraphics[width=0.495\textwidth]{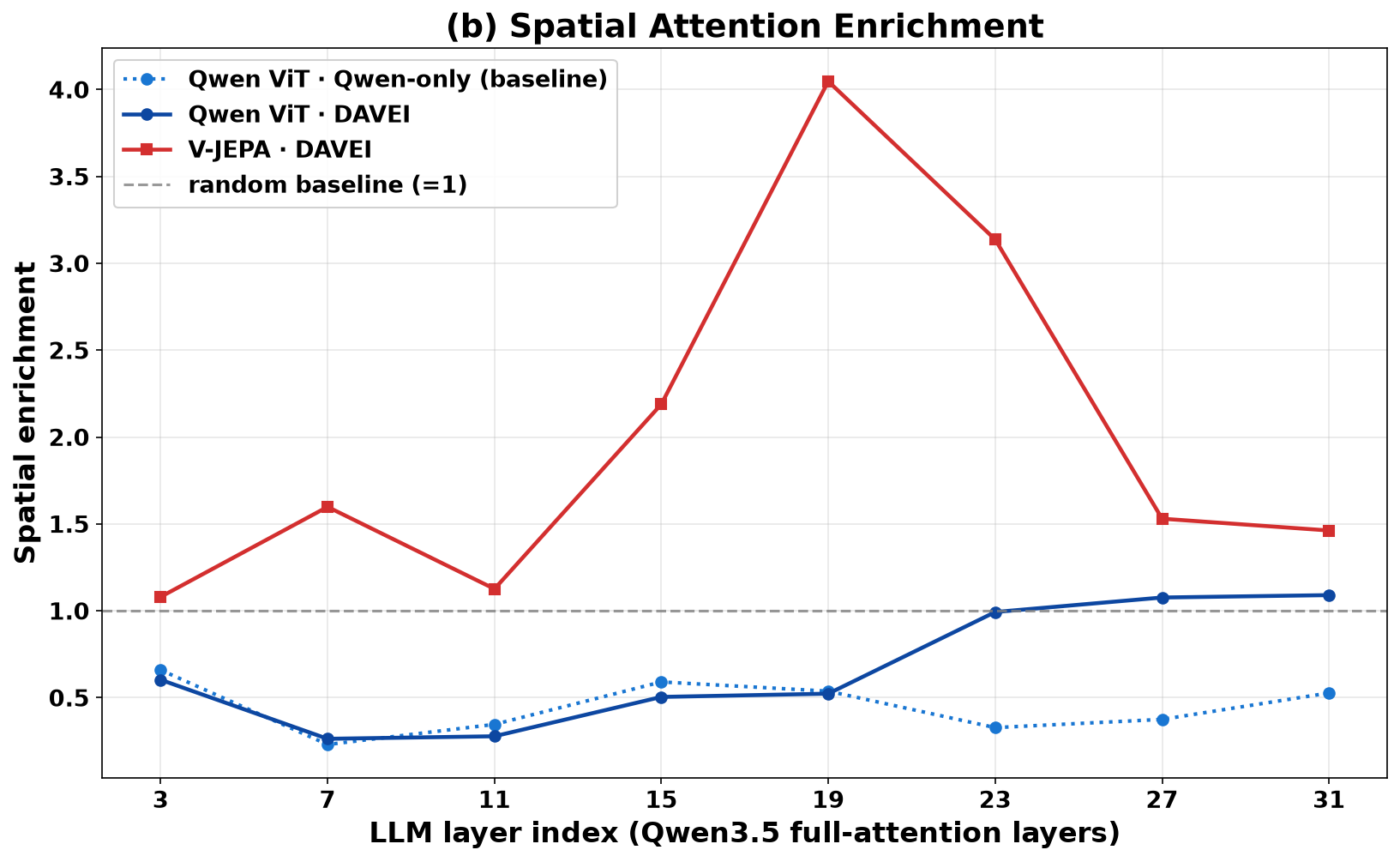}
    \caption{Layer-wise attention density (left) and enrichment over annotated difference regions (right). Encoder-specific density axes reflect different token counts; $1.0$ enrichment is uniform spatial attention.}
    \label{fig:attention_specialization}
\end{figure*}

\begin{table}[t]
\centering
{\small
\setlength{\tabcolsep}{2.0pt}
\begin{tabular}{lccccc}
\toprule
Variant & FGV & Sub & Edit & Lib & BL-A/M\\
\midrule
Qwen3.5 & 75.8 & 67.3 & 29.5 & 83.8 & 64.7 / 64.2\\
+ DINOv3 & 86.1 & 71.9 & 34.3 & 86.4 & 64.5 / 63.6\\
+ VideoMAEv2-P & 85.4 & 71.3 & 33.8 & 85.2 & 65.1 / 64.6\\
+ InternVideo-N-P & 86.6 & 72.4 & 35.0 & 86.5 & 66.3 / 66.6\\
+ V-JEPA 2.1-Sep. & 85.9 & 71.0 & 32.3 & 86.4 & 64.9 / 65.0\\
+ Learned Tokens & 84.3 & 70.1 & 26.9 & 84.9 & 64.7 / 63.9\\
+ V-JEPA 2.1-P (DAVEI) & \textbf{87.6} & \textbf{74.3} & \textbf{36.7} & \textbf{87.0} & \textbf{67.6} / \textbf{68.5}\\
\bottomrule
\end{tabular}\par}
\caption{Auxiliary-representation ablation (\%). FGV, Sub, Edit, Lib, and BL-A/M denote FGVQA, SubtleBench, EditReward, LIBERO-Plus, and BLINK All/Multi; P and Sep. denote pair and separate encoding.}
\label{tab:ablate_representation}
\end{table}

\begin{table}[t]
\centering
{\small
\setlength{\tabcolsep}{4pt}
\begin{tabular}{lcc}
\toprule
Inference condition & FGVQA & SubtleBench \\
\midrule
Qwen3.5 (no injected tokens) & 75.8 & 67.3 \\
DAVEI with shuffled V-JEPA tokens & 83.3 & 70.8 \\
DAVEI with zeroed V-JEPA tokens & 76.1 & 60.4 \\
DAVEI with matched V-JEPA tokens & \textbf{87.6} & \textbf{74.3}\\
\bottomrule
\end{tabular}\par}
\caption{Injected-evidence ablation: accuracy (\%) with matched, cross-sample shuffled, or zeroed V-JEPA tokens.}
\label{tab:ablate_shuffled}
\end{table}

\paragraph{Validating the representation choice.}
Table~\ref{tab:ablate_representation} compares auxiliary representations under the same injection architecture and training protocol. Learned Tokens inserts 196 trainable pseudo-visual tokens, and improves comparison QA over unadapted Qwen, confirming a contribution from shared task supervision and the token interface. Yet generic adaptation does not explain DAVEI's full advantage: joint V-JEPA outperforms learned tokens and separately encoded V-JEPA on all five evaluations. Across the five auxiliary representations with complete results, probe accuracy is positively rank-correlated with downstream performance (mean Spearman's $\rho=0.84$; range $0.70$--$0.98$). InternVideo-Next-Pair ranks second in probing and every downstream evaluation, while joint V-JEPA ranks first throughout, supporting probing-based representation selection.

\paragraph{Dependence on sample-conditioned difference features.}
Table~\ref{tab:ablate_shuffled} tests whether DAVEI uses evidence from the current image pair rather than treating the injected branch as a task-level visual prompt. Matched tokens outperform shuffled tokens by 4.3 points on FGVQA and 3.5 on VLM-SubtleBench, isolating a substantial benefit from sample-aligned evidence beyond the shared adaptation. Although shuffled features retain part of the adaptation benefit, they cannot recover the full gain from evidence matched to the current pair. The zeroed control preserves token positions and sequence length.

\begin{table}[t]
\centering
{\small
\setlength{\tabcolsep}{2.0pt}
\begin{tabular}{lccccc}
\toprule
Variant & FGV & Sub & BL-A/M & MM* & MMB \\
\midrule
Qwen3.5 (0) & 75.8 & 67.3 & 64.7 / 64.2 & 76.0 & 92.2 \\
LoRA (19M) & 85.1 & 71.0 & 62.9 / 65.8 & 68.4 & 88.8\\
Proj.+LoRA (40M) & 88.6 & 72.6 & 64.6 / 66.9 & 67.6 & 80.7\\
DAVEI (21M) & \textbf{87.6} & \textbf{74.3} & \textbf{67.6} / \textbf{68.5} & \textbf{76.0} & \textbf{92.2}\\
\bottomrule
\end{tabular}\par}
\caption{Adaptation-strategy ablation (\%). Parentheses denote trainable parameters; MM* and MMB denote MMStar and MMBench. Other abbreviations follow Table~\ref{tab:ablate_representation}.}
\label{tab:ablate_frozen}
\end{table}

\paragraph{Parameter-efficient intervention.}
Table~\ref{tab:ablate_frozen} evaluates the second design choice behind DAVEI: adapting the comparison interface without modifying either foundation model. On held-out BLINK, which is excluded from training and model selection, DAVEI raises All/Multi accuracy from $64.7/64.2$ to $67.6/68.5$ and improves all but one multi-image subset; the exception is Forensic Detection, which relies primarily on image-intrinsic authenticity cues rather than cross-image difference evidence. The LoRA alternatives obtain smaller BLINK-Multi gains while substantially degrading MMStar and MMBench. Together with the unchanged single-image path, these results show that DAVEI improves out-of-distribution multi-image comparison while retaining the backbone's general capabilities.

\paragraph{Emergent encoder specialization.}
Figure~\ref{fig:attention_specialization} reports sample-averaged attention at each full-attention layer. V-JEPA peaks earlier in density (L15) and spatial enrichment (L19), whereas Qwen density peaks at L23--27 and becomes enriched only in deeper layers; Qwen-only attention remains under-enriched. This complementary trajectory is consistent with an emergent \emph{localize-then-interpret} division of labor: injected V-JEPA tokens highlight differences early, while Qwen tokens increasingly attend to corresponding locations for interpretation. Although attention does not establish causality, its concentration over annotated difference regions accords with the spatial accessibility found by the synthetic probe.

\section{Conclusion}
In this work, we investigate whether failures in difference perception arise before reasoning, when visual representations fail to expose pairwise differences. Controlled probing identifies jointly encoded V-JEPA 2.1 features as the most accessible representation tested, motivating DAVEI, which injects this evidence into a frozen MLLM. Its gains across visual comparison, edit verification, and trajectory selection highlight the potential of difference perception as a general primitive for multimodal verification and decision-making.

\section{Acknowledgments}
This work is supported by the Scientific Research Innovation Capability Support Project for Young Faculty (No. ZYGXQNJSKYCXNLZCXM-I22).

% \newpage

\bibliography{aaai2027}

% Supplementary material for DAVEI.
% This file is included from arxiv.tex so that the supplement remains a single-column appendix.
\providecommand{\suppmissing}[1]{\textbf{[Author input needed: #1]}}

\onecolumn
\appendix

{\centering
\LARGE
\textbf{Diving in Pairs: Probing-Driven Injection for Difference Perception in MLLMs}\\
\Large
\vspace{0.6em}Supplementary Material \\
\vspace{2.0em}
}
\label{sec:supp}

This supplement provides the details needed to reproduce the controlled probing study and the downstream evaluation of DAVEI. We first describe the synthetic data generator and the common probing protocol, then give additional implementation details for DAVEI, its training mixture, and each evaluation benchmark.

\section{Controlled Probing Study}
\label{sec:supp_probe}

\subsection{Synthetic Scene Generation}

Each pair is produced by sampling a source scene, copying its structured scene graph, and applying exactly one atomic intervention to the copy. Each intervention is stored as a structured record containing the affected entity, locality, dimension, operation, before and after values, normalized magnitude, and physical delta. Stable object identifiers preserve explicit before--after correspondence, and all attributes outside the selected intervention are held fixed.

The benchmark contains 6,000 training pairs and 3,000 test pairs, sampled uniformly over the six taxonomy cells. The training and test sets therefore contain 1,000 and 500 examples per cell, respectively. We use seed 42 for scene and intervention sampling. Every pair contains one atomic difference.

\paragraph{Scene composition.}
Each image is rendered on a $512\times512$ canvas. The number of objects is sampled uniformly from 3 to 8, and the size parameter of each object is sampled uniformly from 25 to 80 pixels. An object is accepted only when its center is at least $1.15(s_i+s_j)$ from every previously placed object center. The generator makes at most 50 placement attempts per object and retries a pair if fewer than two objects are successfully placed. Object rotation is sampled uniformly from $[0,360)$ degrees.

The shape vocabulary contains 15 primitives. The angular subset is \{square, triangle, star, pentagon, hexagon, diamond, cross, upward arrow, trapezoid, right triangle, thin rectangle\}, and the rounded subset is \{circle, ellipse, rounded rectangle, semicircle\}. Colors are sampled from a fixed 20-color sRGB palette: red, blue, green, yellow, orange, purple, cyan, pink, brown, teal, goldenrod, coral, navy, olive, maroon, light blue, light green, salmon, slate, and plum.

\paragraph{Background and texture.}
The background is sampled from nine light RGB colors. Every object in every taxonomy cell uses the same striped rendering with a 3-pixel colored line and a 3-pixel gap. A single world-frame stripe angle is sampled uniformly from $[0,180)$ and shared by all objects in the scene. Using stripes in all six cells prevents fill style alone from identifying Global$\times$Semantic; that intervention instead changes the common stripe orientation while preserving object shape, color, position, size, and stripe duty cycle.

\paragraph{Intervention magnitude.}
For each pair, a continuous magnitude $m$ is sampled uniformly from $[0,1]$. Table~\ref{tab:supp_interventions} summarizes the transformation associated with each cell. The magnitude controls perceptual separation within most operations. For Local$\times$Relational removal and swap, it is retained in the metadata but does not alter which object is removed or how far the selected objects are swapped.

\begin{table}[h]
\centering
{\small
\setlength{\tabcolsep}{4pt}
\begin{tabularx}{\textwidth}{l>{\raggedright\arraybackslash}p{0.24\textwidth}>{\raggedright\arraybackslash}X}
\toprule
Cell & Operations & Parameterization \\
\midrule
Local$\times$Physical & color or size & Changes the color or scale of one object while preserving its identity and position. \\
Local$\times$Semantic & shape change & Replaces one object with a different primitive shape while preserving its other attributes. \\
Local$\times$Relational & add, remove, or swap & Changes object existence or exchanges the positions of two objects. \\
Global$\times$Physical & brightness, hue, saturation, or vignette & Applies a scene-wide appearance transformation to the complete image. \\
Global$\times$Semantic & stripe-angle rotation & Rotates the shared stripe orientation of all objects while preserving their attributes. \\
Global$\times$Relational & zoom, pan, or rotation & Applies a coherent viewpoint transformation to the entire scene layout. \\
\bottomrule
\end{tabularx}\par}
\caption{Controlled interventions used by the synthetic diagnostic set.}
\label{tab:supp_interventions}
\end{table}

\paragraph{Difference masks.}
The generator exports silhouette and bounding-box masks as $512\times512$ images, with changed pixels set to 255. Global interventions receive a full-image mask. For a local intervention, the silhouette mask is the union of the affected object's rendered silhouette before and after the change. It therefore covers both locations for a swap, both extents for a size or shape change, and the visible support of an added or removed object. The bounding-box mask is the union of the corresponding axis-aligned before and after boxes. We use the silhouette mask as the pixel-level localization target, resize it to each representation's spatial token grid, and binarize the resized mask.

\begin{figure}[h]
    \centering
    \includegraphics[width=0.47\textwidth]{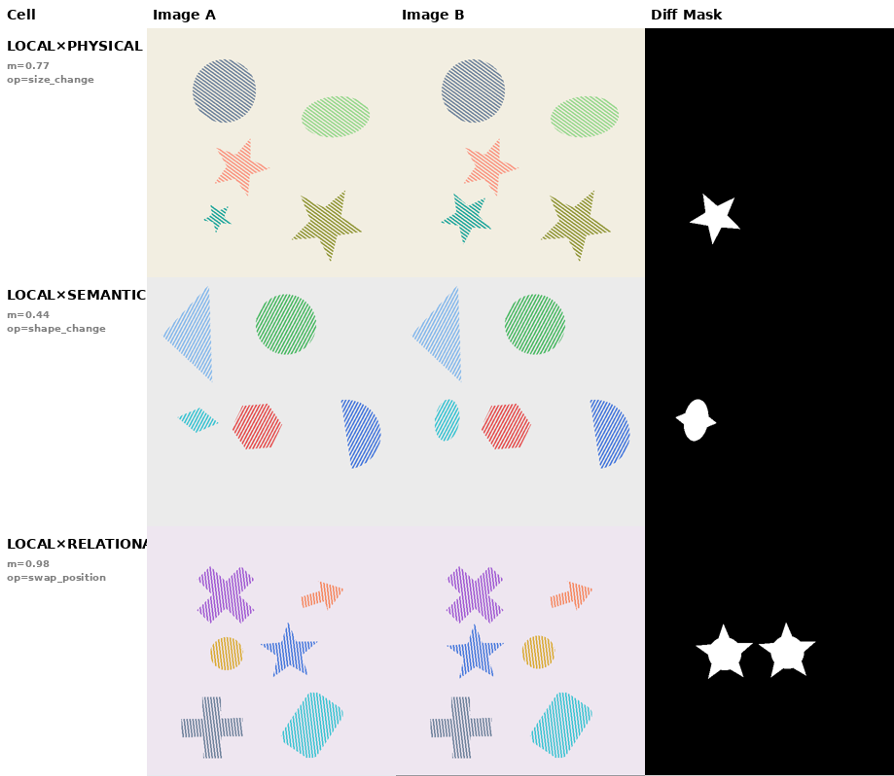}\hfill%
    \includegraphics[width=0.47\textwidth]{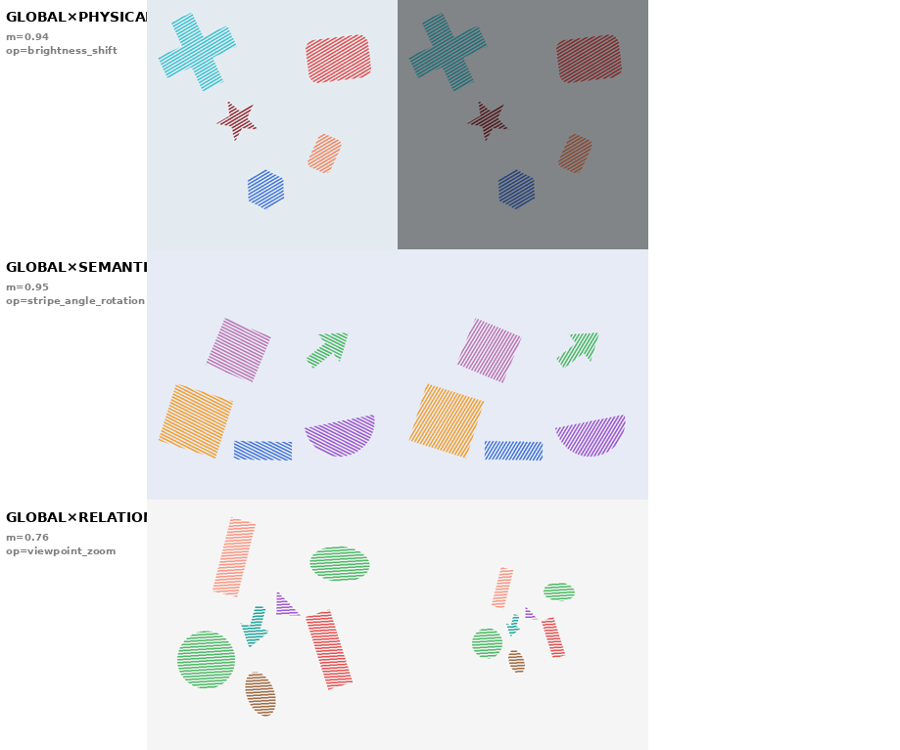}
    \caption{Synthetic examples across the six taxonomy cells, showing local differences (left) and global differences (right). The local examples additionally show the exact difference masks; global interventions use full-image masks.}
    \label{fig:supp_synthetic_examples}
\end{figure}

\subsection{Common Probe Protocol}

Every backbone is frozen. Inputs are resized to $336\times336$ using the normalization associated with the corresponding pretrained checkpoint. Let $F_1,F_2\in\mathbf{R}^{H\times W\times d}$ be the image-aligned token maps. We mean-pool spatial tokens to obtain $f_1,f_2\in\mathbf{R}^{d}$ and form
\begin{equation}
c=[f_1;f_2;f_1-f_2;f_1\odot f_2].
\end{equation}
The category probe is a two-layer MLP applied to $c$ and trained with six-class cross-entropy. The localization probe constructs a spatial comparison feature at each aligned token location,
\begin{equation}
C_{h,w}=[F_{1,h,w};F_{2,h,w};F_{1,h,w}-F_{2,h,w}],
\end{equation}
and trains a two-layer MLP as a binary token classifier. Localization IoU is computed per example from the thresholded prediction and ground-truth token masks and then averaged over the test set.

The comparison vector, MLP depth, optimization budget, data split, and model selection rule are shared across representations. No backbone is fine-tuned, and the synthetic test set is used only for final reporting. For video encoders, independent encoding uses one forward pass per image. Joint encoding uses the ordered pair as one pseudo-video with the same number of frames allocated to each image. Image-aligned output blocks are pooled separately, so the downstream probe has the same input form in both conditions.

\subsection{Backbones and Feature Extraction}

We evaluate CLIP, SigLIP2, DINOv3, MAE, VideoMAEv2, InternVideo-Next, V-JEPA~2.1, and three stages of Qwen3.5-9B. All inputs follow the common $336\times336$ probing resolution, while positional representations are adapted according to the native design of each encoder.

\subsubsection{Position-Encoding Adaptation}

\paragraph{CLIP.}
We use CLIP-ViT-L/14 as the checkpoint. CLIP uses learned absolute spatial embeddings on its native $16\times16$ patch grid. We bicubically interpolate the patch embeddings to the $24\times24$ grid induced by a $336\times336$ input and keep the class-token embedding unchanged. The resized table directly replaces the model's positional embedding at initialization.

\paragraph{SigLIP2.}
We use SigLIP2-so400m-patch14-384 as the checkpoint. SigLIP2 uses learned absolute spatial embeddings on a native $27\times27$ grid. We use official config \texttt{interpolate\_pos\_encoding=True}, which bicubically interpolates the table to $24\times24$ inside the model.

\paragraph{DINOv3.}
We use DINOv3-vitl16-pretrain-lvd1689m as the checkpoint. DINOv3 uses spatial rotary position embeddings computed dynamically during attention, so the $21\times21$ grid produced at $336\times336$ requires no embedding-table interpolation. Its four register tokens are removed before spatial pooling and localization readout.

\paragraph{MAE.}
We use ViT-MAE-L/16 as the checkpoint. MAE uses fixed sinusoidal absolute embeddings on its native $14\times14$ grid. We use the HuggingFace \texttt{interpolate\_pos\_encoding=True} path to bicubically adapt them to the $21\times21$ grid at $336\times336$. At inference, \texttt{mask\_ratio=0.0} retains every patch token.

\paragraph{V-JEPA 2.1.}
We use V-JEPA2.1-ViTL-fpc-384 as the checkpoint. V-JEPA~2.1 uses 3D rotary position embeddings that jointly encode space and time, so no positional table is resized. Its temporal tubelet size is two: independent image encoding uses $[I_i,I_i]$, while joint pair encoding uses $[I_1,I_1,I_2,I_2]$. The wrapper supplies tensors in $(B,C,T,H,W)$ order and partitions the output by temporal tubelet to recover image-aligned token blocks.

\paragraph{VideoMAEv2.}
We use VideoMAEv2-L as the checkpoint. VideoMAEv2 uses one fixed sinusoidal table over the product of temporal and spatial positions. For $336\times336$ inputs, we regenerate this table for the target patch grid rather than interpolate the native table. Independent encoding uses two repeated frames with tubelet size two; joint pair encoding temporarily switches to the table for four pseudo-frames and restores the two-frame table after the forward pass.

\paragraph{InternVideo-Next.}
We use InternVideo-Next-large as the checkpoint. InternVideo-Next uses a 3D sinusoidal embedding whose spatial and temporal components occupy three quarters and one quarter of the embedding dimension, respectively, before concatenation. We regenerate this embedding for the $336\times336$ grid and replace the backbone's positional parameter. Because its tubelet size is one, independent encoding uses one frame and joint pair encoding uses two frames, with the positional table switched accordingly before each forward pass. Four class tokens are removed from the hooked output before probe readout.

\paragraph{Qwen3.5 ViT.}
Qwen3.5 computes 2D rotary embeddings dynamically from the spatial entries of \texttt{grid\_thw}, so resolution changes require no interpolation. A single image is duplicated into two frames to match temporal patch size two and is patchified into Qwen's flattened input format; the resulting temporal grid length is one. Qwen has no class token. We probe the patch tokens before the merger, the tokens after the $2\times2$ spatial merger, and the corresponding visual-token positions in the final language-model layer.

\section{DAVEI Implementation Details}
\label{sec:supp_implementation}

\subsection{Implementation Details}
Here we give the implementation details for DAVEI for architecture in Table~\ref{tab:supp_davei_arch} and training configuration in Table~\ref{tab:supp_training_config}. The common \(336\times336\) resolution applies only to controlled probing. In DAVEI and its representation-source ablations, each auxiliary encoder uses its native input resolution and preprocessing, yielding 576 V-JEPA tokens per image.

\begin{table}[h]
\centering
{\small
\begin{tabular}{ll}
\toprule
DAVEI component & Value \\
\midrule
Qwen backbone & Qwen3.5-9B (frozen) \\
Auxiliary backbone & V-JEPA 2.1 ViT-L/16, 300M (frozen) \\
Temporal tubelet size & 2 \\
V-JEPA input resolution & $384\times384$ \\
V-JEPA tokens/image & 576 \\
Projector input/output widths & 1024/4096 \\
Projector hidden width & 4096 \\
Projector nonlinearity & GELU \\
Projector normalization & LayerNorm \\
Trainable parameters & 21M \\
\bottomrule
\end{tabular}\par}
\caption{DAVEI architecture details.}
\label{tab:supp_davei_arch}
\end{table}

\begin{table}[t]
\centering
{\small
\begin{tabular}{ll}
\toprule
Training setting & Value \\
\midrule
Optimizer & AdamW (betas=(0.9, 0.95)) \\
Projector learning rate & 5e-4 \\
Weight decay & 0 \\
Schedule/warmup & Cosine/0.03 \\
Global batch size & 32 \\
Epochs & 1 \\
Minimum pixels & 262144 \\
Maximum pixels & 1310720 \\
Precision & bf16 \\
Gradient accumulation & 2 \\
Random seed(s) & 42 \\
Hardware & 8x H800 \\
\bottomrule
\end{tabular}\par}
\caption{Optimization and compute configuration.}
\label{tab:supp_training_config}
\end{table}

\section{Training Data and Prompts}
\label{sec:supp_training_data}

\subsection{Training Mixture}

The multi-task mixture contains 141,672 image-pair examples. Of these, 102,702 are difference-oriented QA examples and 38,970 are verification examples. Verification is divided into 12,560 image-edit comparisons and 26,410 embodied state-transition comparisons.

The QA portion spans subtle comparison, temporal and spatial changes, industrial anomaly and quality inspection, controlled synthetic differences, and fine-grained instance comparison. When an official training split exists, we use only that split. Datasets without a training split are reserved for evaluation and do not contribute examples to the mixture.

\begin{table}[h]
\centering
{\small
\begin{tabular}{llll}
\toprule
Source dataset & Official split & Task type  & Kept examples \\
\midrule
Pico-banana~\cite{qian2025pico} & Train & QA  & 59,997 \\
SSV2~\cite{goyal2017ssv2} & Train & QA  & 2,074 \\
VideoOSC~\cite{xue2024videoosc} & Train & QA  & 6,000 \\
Changeit~\cite{souvcek2022changeit} & Train & QA  & 1,232 \\
MVTEC~\cite{bergmann2019mvtec} & Train & QA  & 1,399 \\
VLM4D~\cite{zhou2025vlm4d} & Train & QA  & 1,500 \\
Synthetic & Train & QA  & 9,500 \\
YT8M~\cite{abu2016youtube} & Train & QA  & 1,000 \\
TWIN~\cite{marsili2025same} & Train & QA  & 20,000 \\
EditReward~\cite{wu2025editreward} & Train & edit verification  & 12,560 \\
LIBERO-90~\cite{liu2023libero} & Train & embodied verification & 26,410 \\
\bottomrule
\end{tabular}\par}
\caption{Source-wise training data inventory.}
\label{tab:supp_source_inventory}
\end{table}

\subsection{Prompt Templates}
All tasks use the same interleaved visual interface. A task-specific system message identifies the required output type, while the user message contains the ordered images, task instruction, and any answer choices.

\paragraph{Difference-oriented QA.}
\begin{quote}
\textbf{System:} You are a visual question answering expert. You will be given multiple images along with a question. Your task is to carefully analyze the visual content across all images and answer the question. For multiple-choice questions, select the correct option. For open-ended questions, provide a concise and accurate answer.\\
\textbf{User:} [ordered images] [question] [answer choices, if applicable]
\end{quote}

\paragraph{Image-edit verification.}
\begin{quote}
\textbf{System:} You are an image editing quality evaluator. You will be given three images and an editing instruction. The first image is the original. Image A is the second image and image B is the third image---they are two different edited results. Your task is to compare which edited image better follows the given instruction. Answer with only `A>B' if A is better, `A=B' if they are equal, or `A<B' if B is better.\\
\textbf{User:} [source] [candidate images] [editing instruction]
\end{quote}

\paragraph{Embodied verification.}
\begin{quote}
\textbf{System:} You are a robot manipulation task evaluator. You will be given three images and a task instruction. The first image is the initial scene. Image A is the second image and image B is the third image---they are two different final scenes produced by the robot from the same initial scene. Your task is to compare which final scene better completes the given instruction. Answer with only `A>B' if A is better, `A=B' if they are equally good, or `A<B' if B is better.\\
\textbf{User:} [task instruction] [ordered trajectory observations/candidates]
\end{quote}

\section{Evaluation Protocols}
\label{sec:supp_evaluation}

\subsection{Benchmark Inventory and Metrics}

\paragraph{FGVQA.}
We follow the benchmark's six-domain evaluation and report Pair, Multi, and Total accuracy for each domain. The main-paper Mean is the unweighted mean of the six domain-level Total scores. Pair questions compare two images. For multi-image questions, the reference and candidates retain the benchmark's original order and are jointly supplied to the model. DAVEI uses direct output instead of reasoning-then-answer.

\paragraph{VLM-SubtleBench.}
We evaluate all ten benchmark categories with the original multiple-choice options and report exact multiple-choice accuracy. The predicted option is extracted from the model response; malformed or out-of-range predictions count as incorrect. The overall score is computed over examples rather than as an unweighted mean of category scores.

\paragraph{EditReward-Bench.}
For each source, instruction, and candidate set, the model returns a complete ordering of the $K$ candidates. A prediction is correct only when the entire ordering exactly matches the human reference. We report accuracy separately for $K=2,3,4$ and over all examples.

\paragraph{LIBERO-Plus.}
ImageWAM generates five candidate trajectories for each task and initial state, differing only in sampling seed. Every selector receives the same candidate set. DAVEI compares the instruction-conditioned state transitions and selects one trajectory; success is then measured by executing/evaluating that selected trajectory under the benchmark criterion. Random uniformly samples one of the five candidates. Oracle marks success whenever at least one candidate in the set succeeds, and therefore bounds any selector restricted to this candidate set. Results are reported for the seven perturbation groups and averaged over all evaluated trials.

\paragraph{BLINK, MMStar, and MMBench.}
BLINK is excluded from training and model selection and measures held-out generalization, with All and Multi scores reported separately. MMStar and MMBench use the unchanged single-image path and therefore test retention of the base model's general visual capabilities.
% Author follow-up: identify the official evaluation scripts and exact-match or multiple-choice parsers used for each benchmark.

\begin{table}[h]
\centering
{\small
\setlength{\tabcolsep}{3.2pt}
\begin{tabular}{lllll}
\toprule
Benchmark & Evaluated split & Examples/tasks & Images/candidates & Primary metric \\
\midrule
FGVQA & Test & 12K & pair and multi-image & accuracy \\
VLM-SubtleBench & Test & 12K & image pair & MC accuracy \\
EditReward-Bench & Test & 1471 & $K\in\{2,3,4\}$ & exact ranking \\
LIBERO-Plus & Test & 2008 & $N=5$ rollouts & execution success \\
BLINK & Val & 1901 & single/multi-image & accuracy \\
MMStar & Test & 1500 & single image & accuracy \\
MMBench & Test & 4876 & single image & accuracy \\
\bottomrule
\end{tabular}\par}
\caption{Evaluation inventory.}
\label{tab:supp_eval_inventory}
\end{table}

\section{More Visualizations}
In this section, we give more cases of DAVEI and baseline Qwen3.5 around all downstream tasks. We show both successful and failed cases of DAVEI for further analysis of difference perception.
\subsection{Successful cases \& Failed cases}
\begin{figure}[h]
    \centering
    \includegraphics[width=\linewidth]{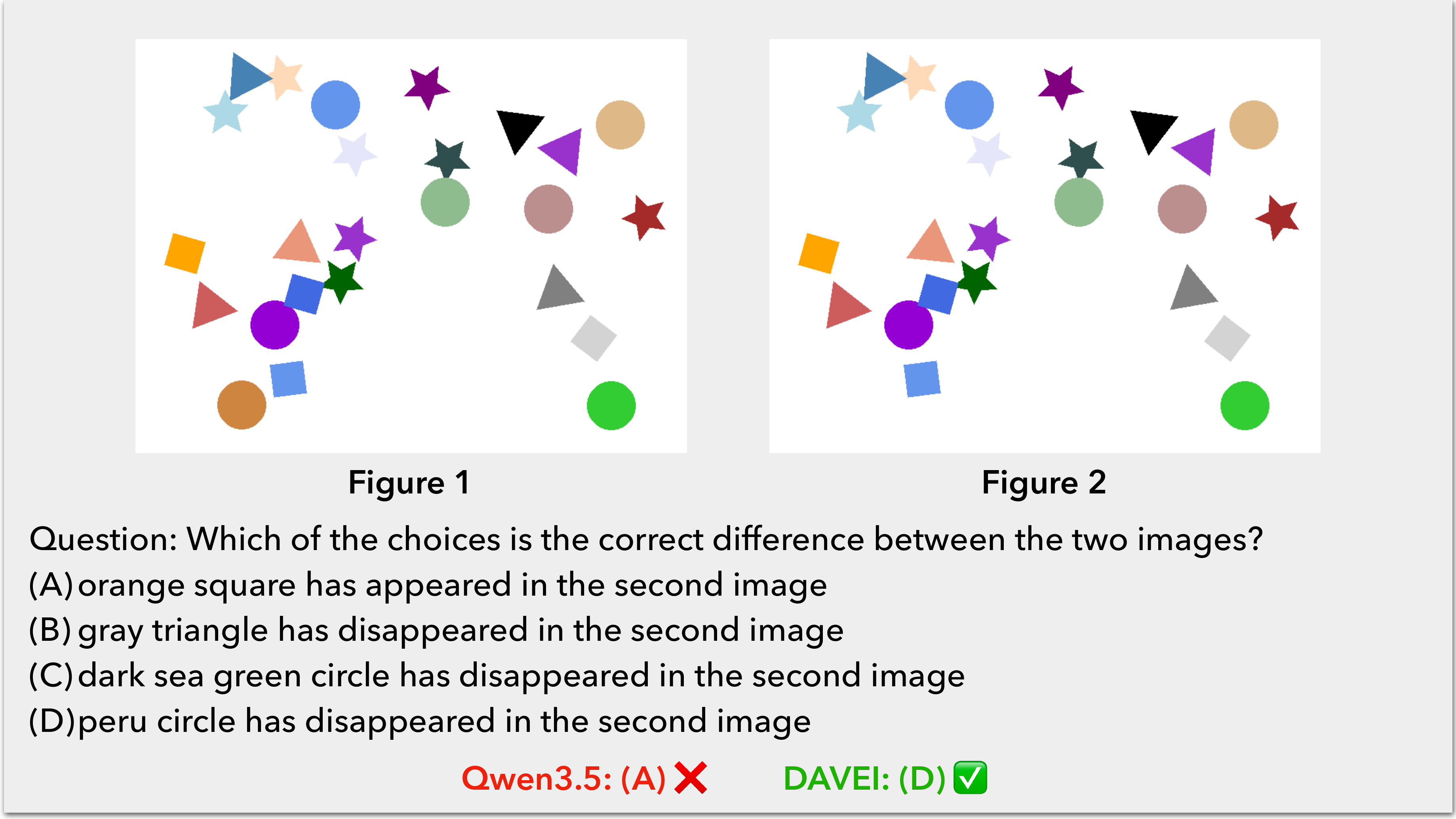}
    \caption{Successful case in VLM-Subtlebench for DAVEI.}
    \label{fig:app_vis_success_1}
\end{figure}

\begin{figure}[h]
    \centering
    \includegraphics[width=\linewidth]{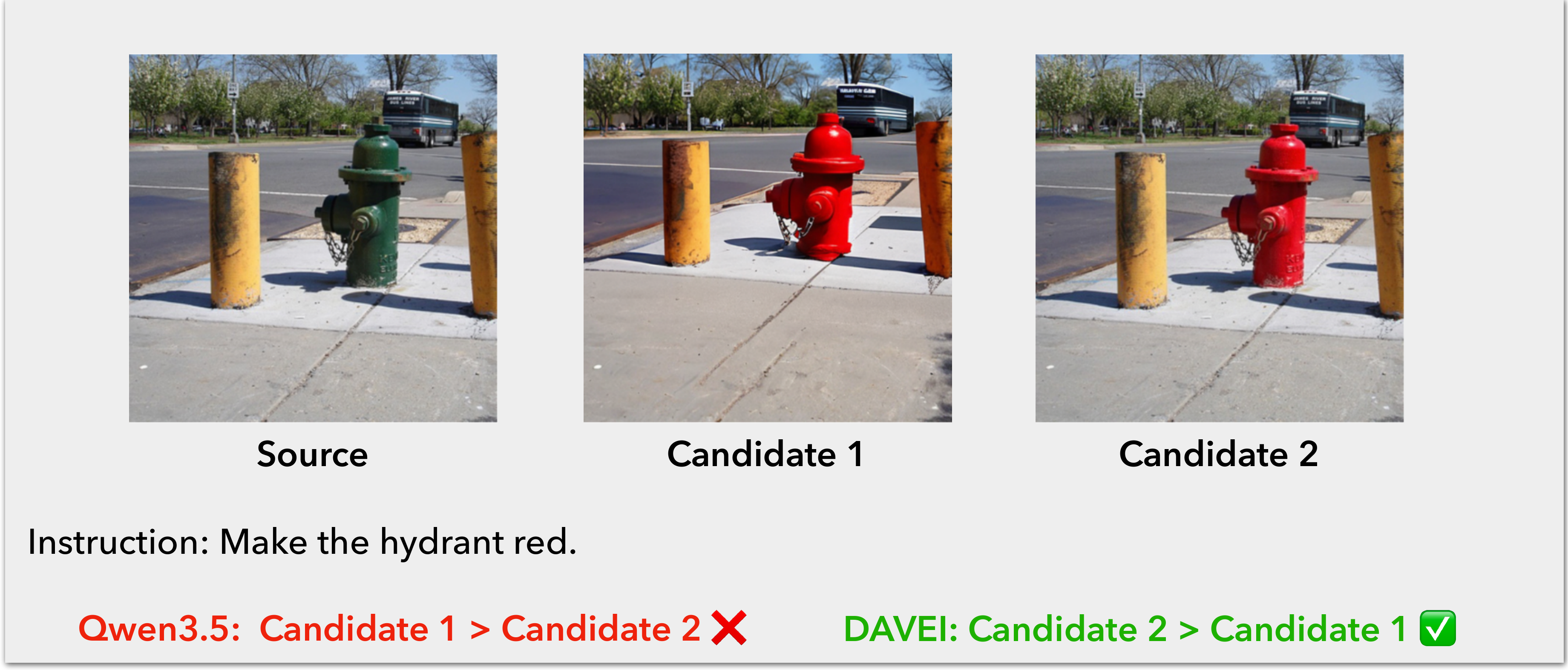}
    \caption{Successful case in EditReward-Bench for DAVEI.}
    \label{fig:app_vis_success_2}
\end{figure}

\begin{figure}[h]
    \centering
    \includegraphics[width=\linewidth]{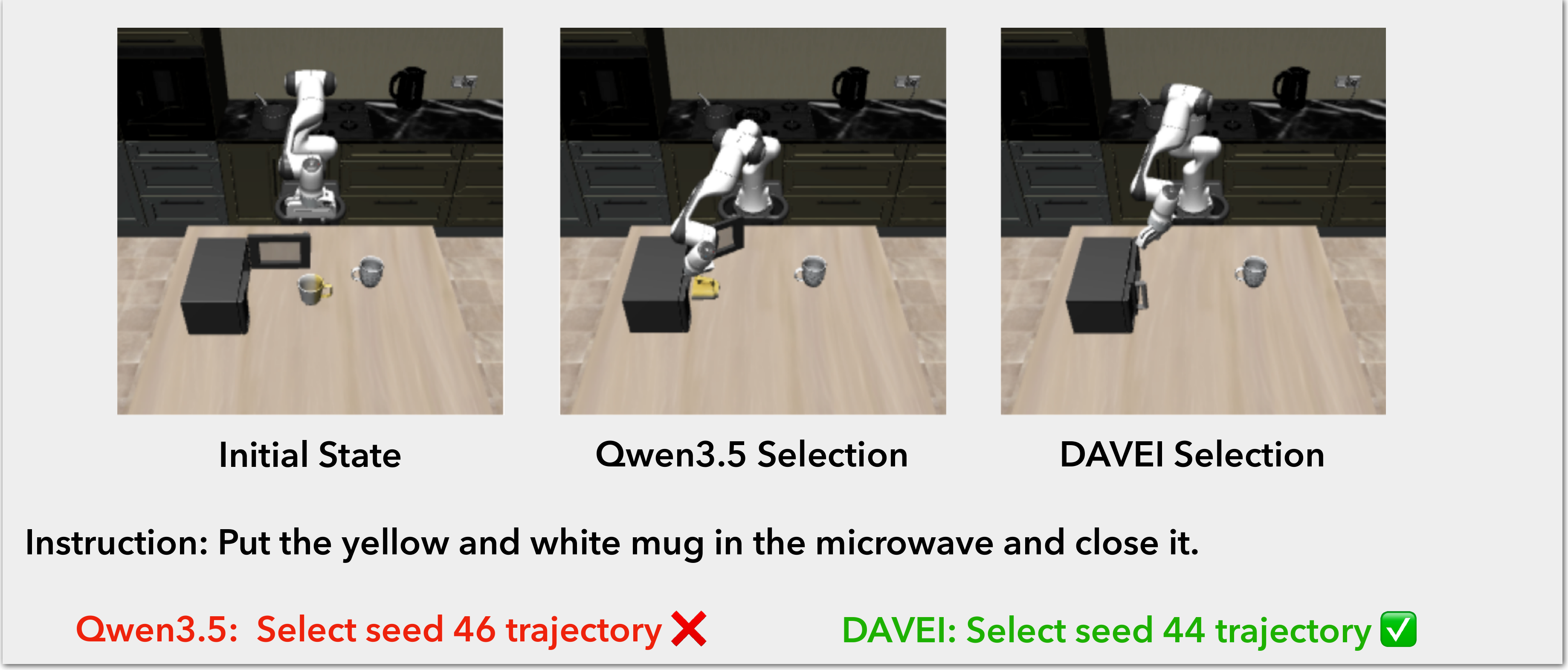}
    \caption{Successful case in Libero-Plus for DAVEI.}
    \label{fig:app_vis_success_3}
\end{figure}

\begin{figure}[h]
    \centering
    \includegraphics[width=\linewidth]{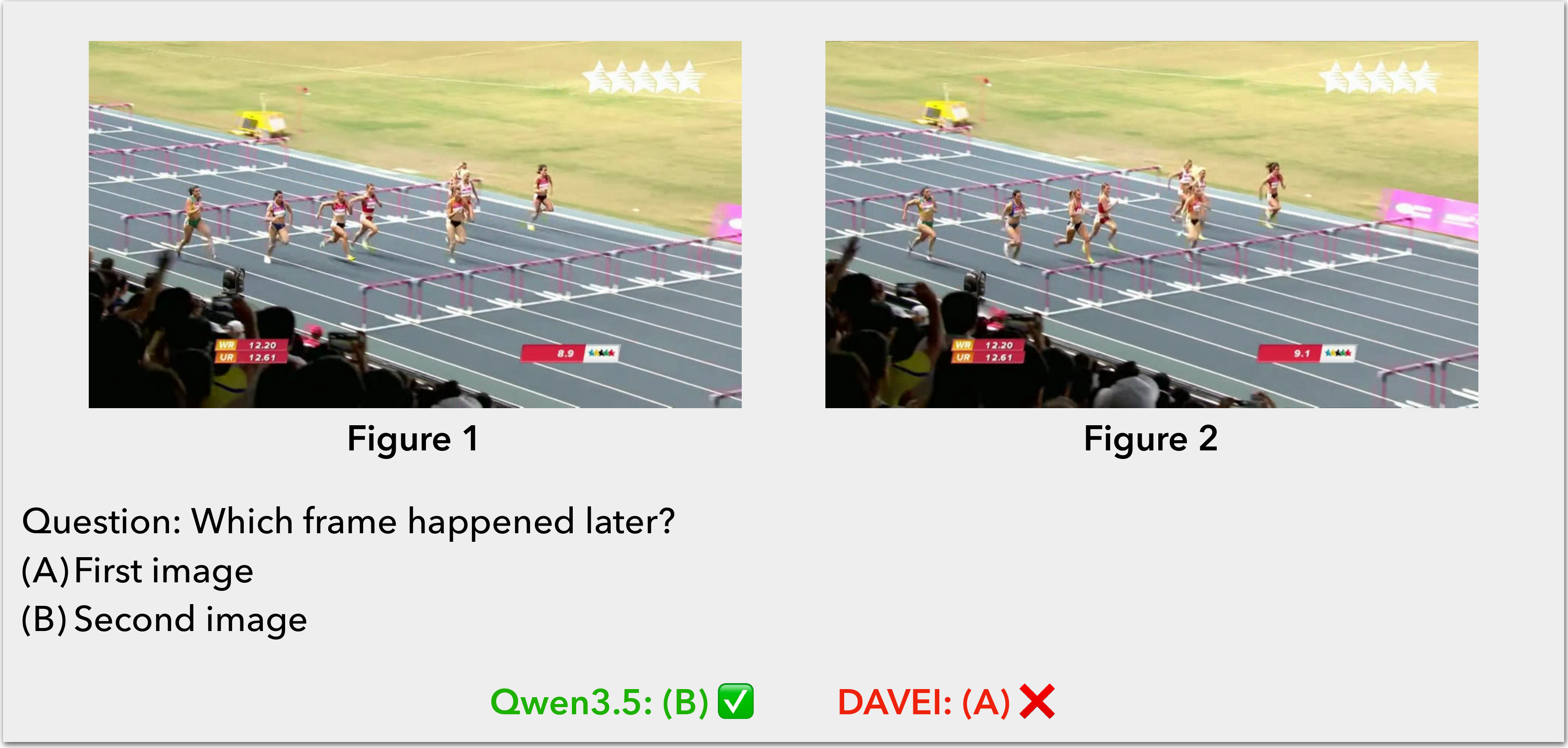}
    \caption{Failed case in VLM-Subtlebench for DAVEI.}
    \label{fig:app_vis_fail_1}
\end{figure}

\begin{figure}[h]
    \centering
    \includegraphics[width=\linewidth]{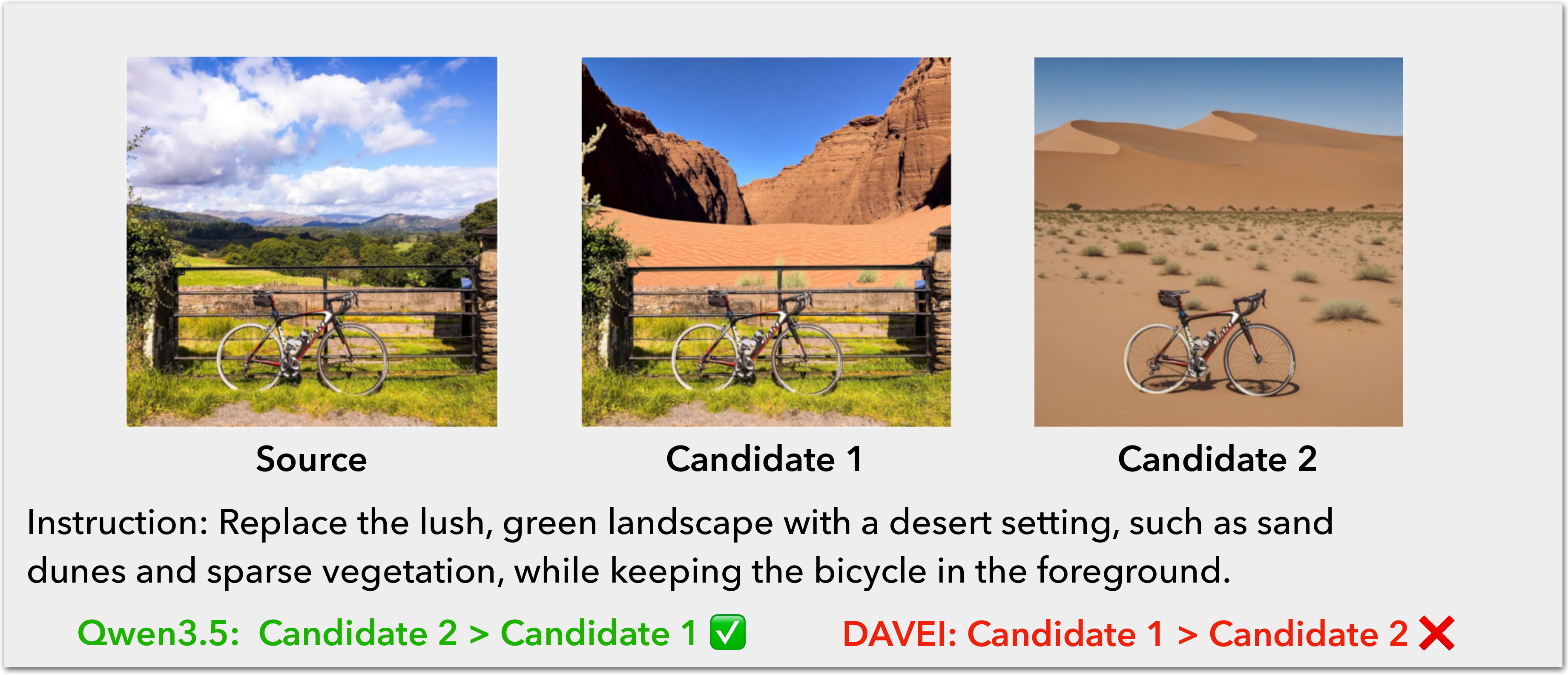}
    \caption{Failed case in EditReward-Bench for DAVEI.}
    \label{fig:app_vis_fail_2}
\end{figure}

\begin{figure}[h]
    \centering
    \includegraphics[width=\linewidth]{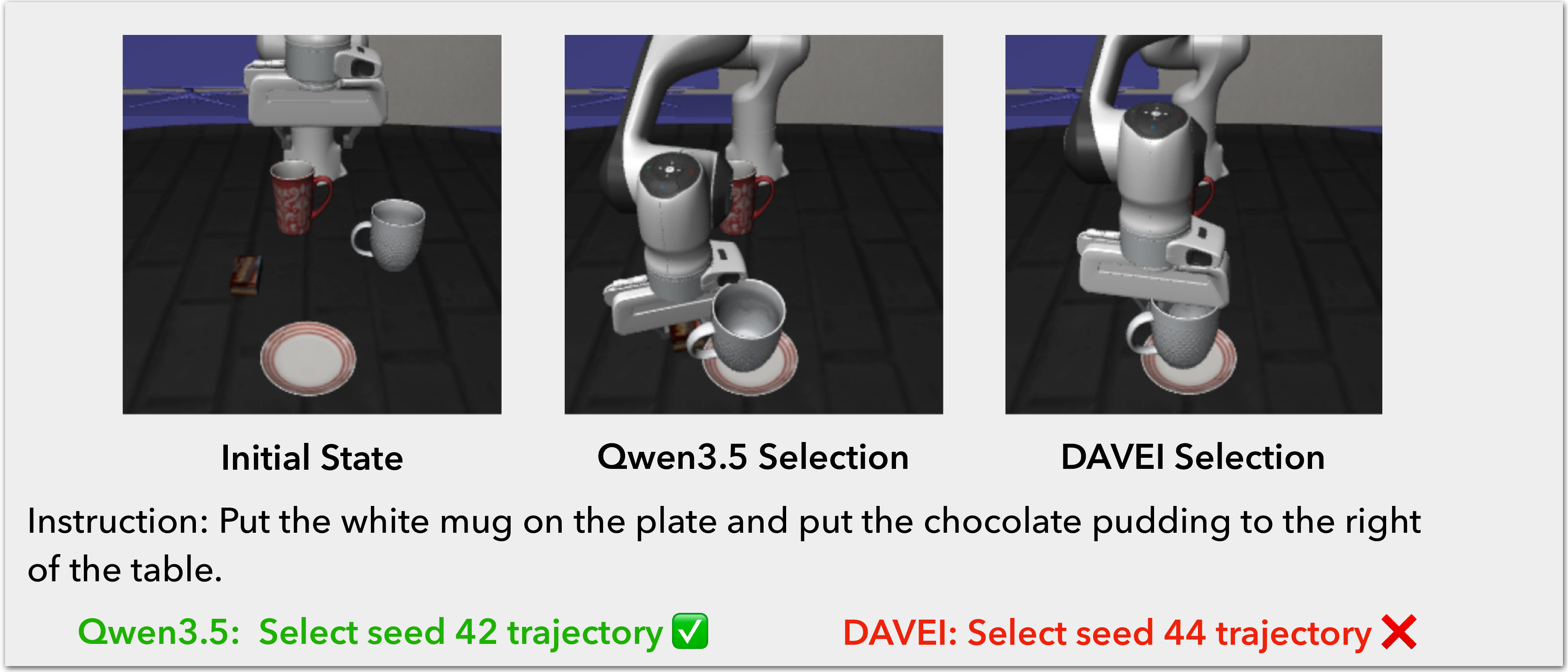}
    \caption{Failed case in Libero-Plus for DAVEI.}
    \label{fig:app_vis_fail_3}
\end{figure}

% \bibliography{aaai2027}


\end{document}